\pdfoutput=1
\documentclass[10pt,cameraready]{ieeeconf}

\usepackage{booktabs}
\usepackage{multirow}
\usepackage{makecell}
\protected\def\amark#1{\textsuperscript{\upshape #1}}
\usepackage{tikz}
\usetikzlibrary{arrows.meta,positioning,calc,shadows,fit}

\title{ClinCards: Turning Clinical Error Descriptions into Training Data for Rehabilitation Exercise Assessment}

\addauthor{Wenyue He\amark{1,*}}{}
\addauthor{Lucas He\amark{2,*,\dag}}{}
\addauthor{Zhonghao Zhan\amark{3}}{}
\addauthor{Krinos Li\amark{3}}{}
\addauthor{Hanyuan Zhang\amark{2}}{}
\addaffiliation{1}{Harbin Medical University}
\addaffiliation{2}{Hawkes Institute, University College London}
\addaffiliation{3}{Imperial College London}
\thanks{\textsuperscript{*}Equal contribution. \textsuperscript{\dag}Corresponding author: \texttt{lucas.he.23@ucl.ac.uk}.}

\begin{document}
\maketitle
\begin{abstract}
Rehabilitation exercise assessment must classify specific movement errors, yet labelled recordings are scarce and
generic synthetic perturbations lack specific error information. We introduce ClinCards: structured error cards,
written by a rehabilitation specialist in training, that state where, how much and when an error occurs. A deterministic
kinematic engine executes each card on correct repetitions to generate labelled erroneous training samples for any
skeleton classifier, changing nothing at inference. On REHAB26, ClinCards improves eight of eleven classifiers,
including five of seven published rehabilitation models, under both leave-one-subject-out (LOSO) and cross-view
protocols (paired 95\% intervals above zero), with MotionBERT best overall (0.644 LOSO and 0.616 cross-view balanced
accuracy). Controls tie gains to card content and the hardest errors. Without real error labels, cards alone detect
KERAAL patient errors as well as instructed recordings (AUROC 0.830). Cards, code and videos will be released upon
acceptance.
\end{abstract}
\section{Introduction}
\label{sec:intro}

Exercise therapy is a first-line treatment for low back pain and a core part of stroke rehabilitation, and much of it
happens at home without a therapist. A useful system must therefore go beyond ``correct'' or ``incorrect'' and name the
error, such as a sideways trunk lean or an arm not raised high enough, so the patient knows what to adjust.
Skeleton-based classifiers \cite{stgcn,ctrgcn,motionbert} and rehabilitation models \cite{rehabpile,keraaltransformer}
can learn this mapping, but only when every error is labelled in training.

Such recordings are scarce. Public rehabilitation datasets hold under a hundred subjects, and most error labels come
from healthy volunteers acting on instruction \cite{rehab24,rehab26,keraal}, leaving only a few dozen repetitions per
error. Classifiers suffer as a result: on REHAB26 \cite{rehab26} (five subjects, fifteen exercise-specific errors),
each of our four core classifiers (three skeleton backbones and a random forest) recognises eight or nine errors in
fewer than 60\% of repetitions, and its weakest error in only 0.15 to 0.32 (Section~\ref{sec:pererror}).

Two existing ideas could supply more training errors, yet both fall short. Generic synthesis perturbs joints by rules
\cite{egpa}: it creates abnormal motion tied to no named clinical error, so it cannot carry an error label. Clinical
knowledge, meanwhile, has entered skeleton recognition only as text prompts or semantic anchors \cite{gap,physioai},
not as motion data. What a clinician knows about an error (segment, size, timing and coupled shifts) is not used to
build examples of it.

\begin{figure}[t]
\centering
\definecolor{cWhere}{HTML}{1F5FAE}
\definecolor{cHow}{HTML}{B4501A}
\definecolor{cWhen}{HTML}{2F6F5E}
\definecolor{cWith}{HTML}{5F6368}
\definecolor{cBarBlue}{HTML}{2374D0}
\definecolor{cBarGrey}{HTML}{939AA1}
\begin{tikzpicture}[font=\scriptsize,
  arr/.style={-{Stealth[length=3.5pt]}, thick},
  bx/.style={draw, rounded corners=2pt, align=center, inner sep=2pt, minimum height=0.95cm, text width=1.82cm}]
\node[draw=gray!60, rounded corners=3pt, fill=gray!5, text width=8.05cm, inner sep=3pt, align=left] (q) at (0,0)
{\itshape ``During the squat the {\color{cWhere}\bfseries\upshape trunk tilts to one side} by
{\color{cHow}\bfseries\upshape 5--12$^\circ$ (mild) or 12--25$^\circ$ (marked)}, most visibly
{\color{cWhen}\bfseries\upshape at the bottom of the squat}, while {\color{cWith}\bfseries\upshape the pelvis shifts
3--8\,cm and the feet stay}.''\upshape\ \ (card C20)};
\node[draw=gray!60, rounded corners=3pt, fill=white, drop shadow={opacity=0.2}, align=left, inner sep=2.5pt,
      text width=2.12cm, anchor=north west] (card) at ($(q.south west)+(0,-0.28)$)
{{\color{cWhere}\bfseries Where} trunk, side\\ {\color{cHow}\bfseries How much} 5--25$^\circ$\\
 {\color{cWhen}\bfseries When} phase 0.3--0.7\\ {\color{cWith}\bfseries With what} pelvis\\[1pt]
 \textbf{Label} \texttt{\tiny TORSO\_TO\_SIDE}};
\node[inner sep=0pt, anchor=north west] (syn) at ($(card.north east)+(0.36,0.04)$)
  {\includegraphics[width=0.96in]{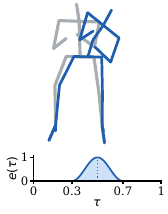}};
\node[anchor=north, align=center, font=\scriptsize, text width=3.1cm] at ($(syn.south)+(0,0.02)$)
  {\scalebox{0.82}{synthetic error with its label}\\
   \scalebox{0.82}{grey: correct; blue: card at 18.5$^\circ$}};
\node[bx, fill=orange!8, anchor=west, text width=1.72cm] (clf) at ($(card.east -| syn.east)+(0.36,0)$)
  {any skeleton classifier; training only};
\draw[arr] (card.east) -- (card.east -| syn.west); \draw[arr] (card.east -| syn.east) -- (clf.west);
\draw[arr] ($(q.south west)+(1.1,0)$) -- ($(card.north west)+(1.1,0)$);
\end{tikzpicture}\\[1pt]
\begin{tikzpicture}
\node[inner sep=0pt, anchor=south west] (bars) at (0,0)
  {\includegraphics[width=0.97\columnwidth]{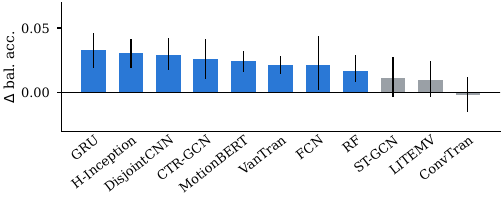}};
\node[anchor=north east, font=\scriptsize, inner sep=1pt, fill=white, fill opacity=0.9, text opacity=1]
  at ($(bars.north east)+(-2pt,1pt)$)
  {\scalebox{0.84}{REHAB26 (LOSO)\enspace {\color{cBarBlue}\rule{5pt}{5pt}}\,CI $>$ 0\enspace {\color{cBarGrey}\rule{5pt}{5pt}}\,incl.\ 0}};
\end{tikzpicture}
\caption{Top: a clinical description fixes where, how much, when and with what an error occurs. ClinCards turns it into
a card executed on correct repetitions to generate labelled training errors (middle: squat vs.\ C20 at 18.5$^\circ$,
peak envelope $e(\tau)$). Bottom: balanced accuracy gain across eleven REHAB26 classifiers under LOSO (five-seed mean;
95\% bootstrap CIs).}
\label{fig:teaser}
\end{figure}

\begin{figure*}[t]
\centering
\definecolor{cWhere}{HTML}{1F5FAE}
\definecolor{cHow}{HTML}{B4501A}
\definecolor{cWhen}{HTML}{2F6F5E}
\definecolor{cWith}{HTML}{5F6368}
\resizebox{0.97\textwidth}{!}{%
\begin{tikzpicture}[font=\scriptsize,
  ttl/.style={font=\footnotesize\bfseries, anchor=south west, inner sep=1pt},
  arr/.style={-{Stealth[length=4pt]}, thick},
  blk/.style={draw, rounded corners=2pt, align=center, inner sep=2pt, minimum width=2.12cm, minimum height=0.74cm},
  neuron/.style={circle, fill=#1, inner sep=0pt, minimum size=3.2pt},
  ptl/.style={font=\footnotesize\bfseries, anchor=base west, inner sep=0pt},
  snow/.pic={\foreach \a in {0,60,...,300}{
             \draw[cWhere, line width=0.55pt, line cap=round] (0,0) -- (\a:0.14);
             \draw[cWhere, line width=0.42pt, line cap=round] (\a:0.07) -- ++(\a+45:0.045);
             \draw[cWhere, line width=0.42pt, line cap=round] (\a:0.07) -- ++(\a-45:0.045);}}]
\node[draw=gray!50, rounded corners=3pt, fill=gray!4, minimum width=3.40cm, minimum height=3.85cm, rotate=-5,
      drop shadow={opacity=0.18}] at (1.84,-2.03) {};
\node[draw=gray!50, rounded corners=3pt, fill=gray!2, minimum width=3.40cm, minimum height=3.85cm, rotate=3,
      drop shadow={opacity=0.18}] at (1.78,-1.96) {};
\node[draw=gray!60, rounded corners=3pt, align=left, text width=3.12cm, inner sep=3.5pt, fill=white,
      anchor=north west, drop shadow={opacity=0.25}, minimum height=3.85cm] (card) at (0.02,-0.04)
{\textbf{C20}\, Trunk leans sideways\\[2pt]
{\color{cWhere}\textbf{Where}}\; trunk, lateral flexion,\\ \quad left or right\\[1.5pt]
{\color{cHow}\textbf{How much}}\; mild 5--12$^\circ$,\\ \quad marked 12--25$^\circ$\\[1.5pt]
{\color{cWhen}\textbf{When}}\; phase 0.3--0.7, peak\\[1.5pt]
{\color{cWith}\textbf{With what}}\; pelvis shifts\\ \quad 3--8\,cm, feet stay; not knees\\ \quad inside or shallow squat\\[2pt]
\textbf{Label}\; squat, \texttt{TORSO\_TO\_SIDE}};
\node[anchor=north west, inner sep=0pt] (cal) at (4.06,-0.02)
  {\includegraphics[width=1.14in]{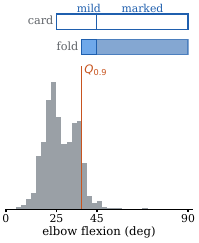}};
\node[anchor=north east, font=\scriptsize, text=cWith, inner sep=1pt] at ($(cal.north east)+(-1pt,-1.22cm)$)
  {\scalebox{0.82}{e.g.\ C12}};
\node[anchor=north, align=center, font=\scriptsize] at ($(cal.south)+(0,0.01)$)
  {\scalebox{0.82}{sources: fold $F$ training only}};
\draw[arr] (3.56,-1.92) -- (3.99,-1.92);
\node[anchor=north west, inner sep=0pt] (ed) at ($(cal.north east)+(0.46,0)$)
  {\includegraphics[width=1.94in]{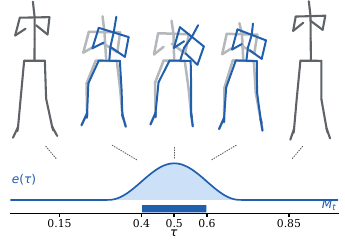}};
\node[anchor=north, align=center, font=\scriptsize] at ($(ed.south)+(0,0.01)$)
  {\scalebox{0.82}{grey: correct source; blue: card C20 at 18.5$^\circ$}};
\draw[arr] ($(cal.east)+(0.05,-0.15)$) -- ($(cal.east)+(0.40,-0.15)$);
\coordinate (p4) at ($(ed.north east)+(0.56,-0.04)$);
\node[blk, fill=blue!7, anchor=north west] (syn) at (p4) {synthetic\\ errors};
\node[blk, fill=gray!8, anchor=north west] (real) at ($(syn.north east)+(0.30,0)$) {real\\ data};
\draw[arr] ($(ed.east |- syn.west)+(0.05,0)$) -- (syn.west);
\coordinate (nc) at ($(syn.south east)!0.5!(real.south west)+(0,-0.96)$);
\node[draw, rounded corners=3pt, fill=orange!8, minimum width=2.16cm, minimum height=0.94cm] (clf) at (nc) {};
\foreach \y [count=\i] in {-0.25,0,0.25} \node[neuron=cHow] (a\i) at ($(nc)+(-0.60,\y)$) {};
\foreach \y [count=\i] in {-0.33,-0.11,0.11,0.33} \node[neuron=cHow] (b\i) at ($(nc)+(0,\y)$) {};
\foreach \y [count=\i] in {-0.13,0.13} \node[neuron=cHow] (c\i) at ($(nc)+(0.60,\y)$) {};
\foreach \i in {1,2,3} \foreach \j in {1,2,3,4} \draw[cHow!60, line width=0.3pt] (a\i) -- (b\j);
\foreach \j in {1,2,3,4} \foreach \k in {1,2} \draw[cHow!60, line width=0.3pt] (b\j) -- (c\k);
\draw[arr] (syn.south) -- (syn.south |- clf.north);
\draw[arr] (real.south) -- (real.south |- clf.north);
\node[anchor=east, align=right] (clflab) at ($(clf.west)+(-0.06,0)$) {unchanged\\ classifier $f$};
\node[draw, rounded corners=2pt, fill=gray!8, align=center, inner sep=2.5pt, minimum height=0.58cm,
      anchor=north west] (txt) at ($(syn.south west |- clf.south)+(0,-0.54)$) {card\\ texts};
\node[draw, rounded corners=2pt, fill=blue!5, align=center, inner sep=3pt, minimum height=0.58cm, right=0.26cm of txt]
  (enc) {\hspace{9pt}text encoder\\ Qwen3-Emb.-8B};
\pic at ($(enc.north west)+(0.21,-0.21)$) {snow};
\node[circle, draw, inner sep=1pt, right=0.26cm of enc] (cosn) {$\cos$};
\draw[arr] (txt) -- (enc);
\draw[arr] (enc) -- (cosn);
\draw[arr, densely dotted] (clf.south -| cosn) -- node[pos=0.36, left, font=\scriptsize, inner sep=2pt] {\scalebox{0.82}{features}} (cosn.north);
\node[draw, dashed, rounded corners=3pt, fit=(txt)(enc)(cosn), inner sep=3.5pt] (hbox) {};
\node[ptl, anchor=north west] at ($(hbox.south west)+(0.02,-0.10)$) {5\enspace Optional card-text head};
\node[ptl] at (0,0.16) {1\enspace Error card};
\node[ptl] at ($(cal.north west |- 0,0.16)$) {2\enspace Per-fold sampler};
\node[ptl] at ($(ed.north west |- 0,0.16)$) {3\enspace Kinematic editor};
\node[ptl] at ($(syn.north west |- 0,0.16)$) {4\enspace Plug-in training};
\end{tikzpicture}}
\caption{ClinCards pipeline. \textbf{1} Error card (Section~\ref{sec:cards}) stating where, how much, when, coupled
changes and dataset label. \textbf{2} Per-fold sampler (Section~\ref{sec:sampler}) drawing fold-$F$ training sources and
calibrating mild bounds to natural variation (shown for C12 elbow flexion over 1,335 correct repetitions,
$Q_{0.9}=37.4^\circ$). \textbf{3} Kinematic editor (Section~\ref{sec:editor}) executing the card via envelope $e(\tau)$
(C20 squat, front view; mask $M_t$: $e>0.5$). \textbf{4} Plug-in training of an unchanged classifier
(Section~\ref{sec:plugin}). \textbf{5} Optional card-text head (Section~\ref{sec:head}) matching backbone features to
frozen card-text embeddings (snowflake).}
\label{fig:method}
\end{figure*}

Our key observation is that a clinical error description is already close to an executable program. A therapist's note
on a sideways squat lean fixes the moving segment, magnitude range, time window and coupled pelvic shift
(Fig.~\ref{fig:teaser}). We encode each description as a structured error card and execute it with a deterministic
kinematic editor on correct training repetitions, keeping bone lengths fixed, feet grounded and mild magnitudes
calibrated per fold. Synthetic samples inherit their card's dataset label and join training without altering inference.
All cards were authored by a rehabilitation specialist in training from clinical knowledge and published error
definitions without seeing any test recording, and were frozen before any test run.

Our contributions are threefold:
\textbf{(1)~Executable cards.} We release ClinCards, 21 error cards covering three public datasets, with a deterministic
kinematic editor and per-fold calibration (all cards in the supplement).
\textbf{(2)~Training-time plug-in.} On REHAB26, card synthesis improves eight of eleven classifiers, including five of
seven published rehabilitation models, with paired 95\% CIs above zero under LOSO and cross-view evaluation; MotionBERT
with cards is best overall (0.644 and 0.616) at unchanged inference cost.
\textbf{(3)~Gains and limits.} Controls tie gains to card content and the hardest errors; cards alone match instructed
recordings for patient error detection, while multi-class patient naming and false alarms on correct repetitions remain
open limits.
\section{Related Work}
\label{sec:related}

\textbf{Rehabilitation and fitness assessment.} Rehabilitation datasets record skeletons of correct and erroneous
repetitions: UI-PRMD \cite{uiprmd} and REHAB24-6 \cite{rehab24} give binary labels, KIMORE \cite{kimore} gives
clinical scores, and only KERAAL \cite{keraal}, REHAB26 \cite{rehab26} and TRSP \cite{trsp} name specific errors or
compensations. Fitness datasets label healthy users' form errors, as in Fitness-AQA \cite{fitnessaqa}, while EC3D
\cite{ec3d} records instructed mistakes for corrective feedback. Methods span joint-angle features with classical
classifiers \cite{zhi2017}, graph and Transformer models \cite{keraaltransformer}, and the Rehab-Pile cross-subject
benchmark \cite{rehabpile}. All learn error types solely from labelled recordings, which remain scarce and mostly
instructed.

\textbf{Synthetic human motion.} Standard skeleton augmentation (rotation, scaling, temporal jitter) preserves the
label. Error-guided pose augmentation \cite{egpa} applies generic joint perturbations to create incorrect samples, and
ExeChecker \cite{exechecker} learns from correct-incorrect pairs. Rendered synthetic humans expand viewpoints
\cite{surreact}, while text-to-motion models generate everyday actions from text \cite{t2m,mdm}. Because these
generators are not conditioned on clinical mechanics, they offer neither control over error magnitude and timing nor
any guarantee that a generated sequence exhibits the named error.

\textbf{Clinical knowledge in skeleton recognition.} Prior work uses action or physiotherapy descriptions as text
prompts or semantic anchors \cite{gap,physioai}. We instead treat clinical knowledge as an executable specification
that creates labelled motion data. As our controls and wording ablation show (Section~\ref{sec:controls}, Table~S12),
gains come from executing the cards rather than from their text phrasing.
\section{Method}
\label{sec:method}

\subsection{Task and overview}
\label{sec:setting}
Participants perform an exercise repeatedly; each skeleton sequence is labelled either correct or with one of the
exercise's defined errors, and the task is to predict that label for an unseen person. Because real errors are scarce,
ClinCards turns clinical descriptions into synthetic training errors applied to correct repetitions of the training
subjects (Fig.~\ref{fig:method}). Four core stages make up the pipeline: error cards (\textbf{1},
Section~\ref{sec:cards}), per-fold sampling and calibration (\textbf{2}, Section~\ref{sec:sampler}), deterministic
kinematic execution (\textbf{3}, Section~\ref{sec:editor}) and plug-in training (\textbf{4}, Section~\ref{sec:plugin}),
with an optional card-text head for label-free error detection (\textbf{5}, Section~\ref{sec:head}).

\subsection{Error cards}
\label{sec:cards}
Each card encodes one error in clinical terms across four fields (Fig.~\ref{fig:method}, \textbf{1}): \textbf{Where}
(moving segment, joints, motion type such as lateral flexion or off-plane drift, direction and side), \textbf{How much}
(mild and marked ranges in degrees, centimetres or fractions of normal amplitude), \textbf{When} (phase window and
ramp, plateau or peak profile) and \textbf{With what} (coupled adjustments such as a 3--8\,cm pelvic shift with feet
fixed, confusable errors to avoid and a plain summary), plus its bound dataset label codes.

Together, 21 cards cover three datasets (all 21 are tabulated in Table~S2 of the supplement): KERAAL \cite{keraal}
(three low-back-pain exercises, three errors each, covered by 8 cards as one covers insufficient arm elevation in two
exercises; Section~S2), REHAB26 \cite{rehab26} (three exercises, five errors each, 13 distinct error codes and 13 cards
since elevated shoulder and bent arm repeat across exercises), and TRSP \cite{trsp} (three reaching compensations
shared by three REHAB26 cards). Cards span three operator types, such as trunk lateral lean (C03, angle), inward knee
collapse (C13, distance) and insufficient arm abduction (C21, ratio).

A rehabilitation specialist in training wrote all cards from clinical knowledge and the written dataset definitions
without viewing any test clip; only KERAAL group~3 (healthy volunteers simulating errors) served as development
reference, and all revisions after clinical review used only development syntheses and statistics.

\subsection{Executing a card}
\label{sec:editor}
Skeletons map to a canonical 21-joint layout (the 17 Human3.6M joints \cite{h36m} plus heels and toes) in a
pelvis-centred frame scaled by torso length. The editor is a deterministic geometric program, not a learned generator:
it rotates a joint and its descendant joints in the kinematic tree about a pivot and axis, translates the pelvis with
the upper body when required, and re-solves the legs via two-bone inverse kinematics with feet planted so bone lengths
never change (in seated TRSP reaching, the hand keeps its recorded path). Each card binds once to an operator built
from these primitives (fixing segment, pivot, axis and coupled shifts), while its ranges, phase window, profile and side
are read from the structured card file. All operators were implemented from the card texts and frozen with the cards
before any test run.

Given a correct repetition $X=(\mathbf{x}_1,\dots,\mathbf{x}_T)$ with 3D joint positions
$\mathbf{x}_{j,t}\in\mathbb{R}^3$ for joint $j$ at frame $t$, card $c$ and sampled magnitude $m$, the editor turns the
phase window and profile into a temporal envelope $e(\tau)$ over normalised time $\tau=t/T$. The envelope is 0 outside
the window and rises smoothly to 1 inside it as a plateau, ramp or single peak (Fig.~\ref{fig:method}, \textbf{3}),
scaling the edit so the error appears, holds and fades naturally. Frames with $e(\tau)>0.5$ define a binary frame mask
$M_t$ for frame-level supervision in the optional card-text head (Section~\ref{sec:head}).

\emph{Angular cards} (11 of 21, e.g.\ trunk lean, bent elbow, off-plane arm) rotate segment joints $S_c$ about pivot
$\mathbf{p}_t$ and body-frame axis $\mathbf{a}_t$ by $e(\tau)\,m$:
\begin{equation}
\mathbf{x}'_{j,t}=\mathbf{p}_t+R\big(\mathbf{a}_t,\,e(\tau)\,m\big)\,(\mathbf{x}_{j,t}-\mathbf{p}_t),\qquad j\in S_c ,
\label{eq:rotate}
\end{equation}
with axis-angle rotation $R$. Trunk tilts split across lumbar and thoracic joints, and hanging arms keep their world
orientation.

\emph{Displacement cards} (4 of 21: shoulder elevation, knees inside, knees forward, heels lifted) shift a target joint
by $e(\tau)\,m$ centimetres along the card direction (upwards, inwards or forwards) by rotating its supporting segment
about a fixed anchor (knee about the hip--ankle line, foot about the toe); child joints follow with feet planted.

\emph{Ratio cards} (6 of 21) shrink insufficient-range movements inside the error window to $m$ times the median
excursion of that person's correct repetitions, replacing sources already that small. Anchoring to each person's own
median ensures flexible movers still leave their normal range. Videos that show every REHAB26 card at mild and
marked levels beside a real repetition of the same person and label will be released with the code.

\subsection{Sampling with per-fold calibration}
\label{sec:sampler}
In each fold $F$, the sampler draws exclusively from the correct repetitions $C_F$ of that fold's training subjects,
never touching test subjects or patients. Each draw selects a source repetition, a matching card, a severity (marked
with probability 0.5), a magnitude uniformly within that severity's range, a valid side and phase-endpoint shifts up to
$\pm0.05$.

Because some measured quantities fluctuate even in correct form (such as slight elbow flexion during arm abduction), one
frozen calibration rule keeps mild synthetic errors above training-fold normal variation (Fig.~\ref{fig:method},
\textbf{2}). For the five naturally varying cards (arm drift, shoulder rise, head tilt, elbow flexion and inward knee
offset; C09 to C13) with mild range $[\underline{m}_c, \overline{m}_c]$, the calibrated lower bound is
\begin{equation}
\underline{m}'_c=\max\big(\underline{m}_c,\;Q_{0.9}\{q_c(X):X\in C_F\}\big),
\label{eq:calib}
\end{equation}
the 90th percentile over $C_F$ (using deviation from each subject's median for C10 and C13; Section~S3). If
$\underline{m}'_c$ reaches $\overline{m}_c$, the card uses marked magnitudes only; if it reaches the marked upper
bound, the card is skipped in that fold.

\subsection{Plug-in training and inference}
\label{sec:plugin}
Each classifier $f$ keeps its published architecture and recipe. Every epoch $k$, $\rho\,|C_F|$ freshly drawn synthetic
errors $S_F^{(k)}$ join the fold's real labelled data $D_F$, each carrying its card's dataset label. Training minimises
class-balanced cross-entropy:
\begin{equation}
\mathcal{L}=\frac{1}{|B|}\sum_{(X,y)\in B} w_y\,\mathrm{CE}\big(f(X),y\big),\qquad B\subset D_F\cup S_F^{(k)},
\label{eq:loss}
\end{equation}
with weights $w_y$ inversely proportional to class counts. Verbatim external pipelines (Rehab-Pile) and non-iterative
models (random forest) receive one draw. The synthesis ratio $\rho$ is the sole added hyper-parameter, tuned on a
subject-disjoint development split (Section~\ref{sec:setup}). Deployed models keep identical size and speed, needing
no cards at inference.

\begin{table*}[t]
\centering
\caption{Card synthesis as a training-time plug-in on REHAB26 (14 pooled classes: correct and 13 error codes).
Balanced accuracy, five-seed mean (five Rehab-Pile runs; SDs and CIs in Table~S7).
$\Delta$: cards minus original, paired over the same samples with 95\% subject-level bootstrap CI (computed before
rounding). Bold in +~Cards: best per protocol; bold in $\Delta$: 95\% CI excludes 0; $^{*}$: also after Holm
correction. $^\dagger$~Original code and recipe on our folds.}
\label{tab:main}
\footnotesize
\renewcommand{\arraystretch}{1.06}
\setlength{\tabcolsep}{4pt}
\begin{tabular*}{\textwidth}{@{\extracolsep{\fill}}lcccccc@{}}
\toprule
& \multicolumn{3}{c}{Leave-one-subject-out (LOSO)} & \multicolumn{3}{c}{Cross-view (train $\le$45$^\circ$, test $\ge$60$^\circ$)} \\
\cmidrule(lr){2-4}\cmidrule(l){5-7}
Classifier & Original & + Cards & $\Delta$ [95\% CI] & Original & + Cards & $\Delta$ [95\% CI] \\
\midrule
\multicolumn{7}{@{}l}{\emph{Published rehabilitation models (Rehab-Pile~\cite{rehabpile}), reproduced$^\dagger$}} \\
FCN & 0.519 & 0.540 & \textbf{$+$0.021}\,{\footnotesize [$+$0.003, $+$0.043]} & 0.472 & 0.501 & \textbf{$+$0.029}$^{*}$\,{\footnotesize [$+$0.017, $+$0.042]} \\
LITEMV & 0.572 & 0.582 & $+$0.010\,{\footnotesize [$-$0.003, $+$0.024]} & 0.543 & 0.537 & $-$0.006\,{\footnotesize [$-$0.032, $+$0.013]} \\
GRU & 0.507 & 0.541 & \textbf{$+$0.033}$^{*}$\,{\footnotesize [$+$0.019, $+$0.046]} & 0.465 & 0.491 & \textbf{$+$0.026}\,{\footnotesize [$+$0.003, $+$0.044]} \\
DisjointCNN & 0.575 & 0.604 & \textbf{$+$0.029}$^{*}$\,{\footnotesize [$+$0.018, $+$0.042]} & 0.527 & 0.575 & \textbf{$+$0.048}$^{*}$\,{\footnotesize [$+$0.026, $+$0.086]} \\
ConvTran & 0.563 & 0.562 & $-$0.002\,{\footnotesize [$-$0.014, $+$0.012]} & 0.503 & 0.528 & $+$0.025\,{\footnotesize [$-$0.009, $+$0.064]} \\
VanTran & 0.507 & 0.529 & \textbf{$+$0.022}$^{*}$\,{\footnotesize [$+$0.015, $+$0.028]} & 0.463 & 0.481 & \textbf{$+$0.018}$^{*}$\,{\footnotesize [$+$0.008, $+$0.029]} \\
H-Inception & 0.544 & 0.575 & \textbf{$+$0.030}$^{*}$\,{\footnotesize [$+$0.019, $+$0.041]} & 0.495 & 0.538 & \textbf{$+$0.043}$^{*}$\,{\footnotesize [$+$0.031, $+$0.056]} \\
\midrule
\multicolumn{7}{@{}l}{\emph{Skeleton backbones with their original classification heads}} \\
ST-GCN & 0.571 & 0.582 & $+$0.011\,{\footnotesize [$-$0.003, $+$0.027]} & 0.519 & 0.535 & $+$0.016\,{\footnotesize [$-$0.001, $+$0.032]} \\
CTR-GCN & 0.560 & 0.586 & \textbf{$+$0.026}$^{*}$\,{\footnotesize [$+$0.011, $+$0.041]} & 0.490 & 0.530 & \textbf{$+$0.040}$^{*}$\,{\footnotesize [$+$0.014, $+$0.056]} \\
MotionBERT & 0.619 & \textbf{0.644} & \textbf{$+$0.025}$^{*}$\,{\footnotesize [$+$0.017, $+$0.032]} & 0.591 & \textbf{0.616} & \textbf{$+$0.025}$^{*}$\,{\footnotesize [$+$0.015, $+$0.036]} \\
\midrule
\multicolumn{7}{@{}l}{\emph{Joint-angle features with a random forest}} \\
Random forest & 0.565 & 0.581 & \textbf{$+$0.017}$^{*}$\,{\footnotesize [$+$0.009, $+$0.029]} & 0.525 & 0.549 & \textbf{$+$0.024}$^{*}$\,{\footnotesize [$+$0.009, $+$0.037]} \\
\bottomrule
\end{tabular*}
\end{table*}

\subsection{Card-text head}
\label{sec:head}
A standard plug-in head predicts only error classes with real training labels. When no real error labels exist, an
optional card-text head sits on a skeleton backbone $h$ (Fig.~\ref{fig:method}, \textbf{5}) so one model trained on
correct repetitions and card synthesis can flag erroneous repetitions and score cards. Each card's short clinical
description bank $\mathcal{T}_c$ (Section~S2) is embedded once by a frozen encoder $\phi$ (Qwen3-Embedding-8B
\cite{qwen3emb}); linear maps $W_s, W_t$ project skeleton and text features into a shared space, scoring card $c$ as
\begin{equation}
s_c(X)=\frac{\kappa}{|\mathcal{T}_c|}\sum_{u\in\mathcal{T}_c}\cos\big(W_s h(X),\,W_t\,\phi(u)\big),
\label{eq:head}
\end{equation}
among the exercise's cards with learned temperature $\kappa$, alongside a binary error-detection head. Training
combines multi-positive InfoNCE \cite{cpc}, binary cross-entropy, a body-part term and a per-frame mask term ($M_t$).
We test it on label-free patient detection (Section~\ref{sec:zeroshot}) and withheld errors (Table~S12).
\section{Experiments}
\label{sec:experiments}

\subsection{Setup}
\label{sec:setup}
\textbf{Data and protocols.} REHAB26 is our main benchmark for multi-class error naming and cross-view generalisation,
KERAAL supplies the development split for tuning $\rho$ and a patient test for label-free detection, and KERAAL
multi-class plus TRSP stroke survivors act as patient-transfer stress tests. REHAB26-ViewAngles \cite{rehab26} records
five healthy adults in arm abduction, squat and shoulder extension with instructed errors across three cameras (yaw
0$^\circ$--90$^\circ$); we use its 3D MediaPipe skeletons \cite{mediapipe} (4,995 samples) under five-fold LOSO (all
cameras) and cross-view (train $\le$45$^\circ$, test $\ge$60$^\circ$). KERAAL \cite{keraal} trains on healthy
participants (including simulating volunteers) and tests on 222 labelled clips of six low-back-pain patients. TRSP
\cite{trsp} labels every frame of robot-assisted reaching (ten healthy volunteers, nine stroke survivors), classified
per frame from its 31-frame window \cite{zhi2017}. Tuning $\rho\in\{0.5,1,2,4\}$ on KERAAL simulating volunteers (leave
one volunteer out, subject-disjoint from all test sets) gave 4 for ST-GCN, 2 for CTR-GCN, and 0.5 for MotionBERT and
random forest; Rehab-Pile used $\rho=1$ without tuning.

\textbf{Classifiers.} The eleven classifiers match Table~\ref{tab:main}: (1)~seven Rehab-Pile models \cite{rehabpile}
with original code and recipe (1,500 epochs, batch 64, five runs); (2)~ST-GCN \cite{stgcn} and CTR-GCN \cite{ctrgcn}
(official heads, Adam, lr $10^{-3}$, 60 epochs, batch 32, 100 frames, rotation/scaling/jitter) plus MotionBERT
\cite{motionbert} (fine-tuned encoder, AdamW, 30 epochs, two 81-frame views); and (3)~a 500-tree random forest on
joint-angle statistics. All train per exercise on one NVIDIA GH200 GPU.

\textbf{Metrics and statistics.} Multi-class balanced accuracy weights every error equally. Each REHAB26 model predicts
six classes per exercise; pooling merges correct and the two shared codes (elevated shoulder, bent arm) into 14 pooled
classes (correct + 13 error codes), whereas Section~\ref{sec:pererror} breaks down all 15 exercise-error pairs and 3
correct classes. Macro F1 is in Table~S8; detection uses binary balanced accuracy and AUROC. All setups ran five seeds.
95\% percentile CIs use a 10,000-resample subject-level bootstrap (keeping each subject's repetitions together,
averaged over seeds; paired differences resample the same subjects and are significant when excluding 0). With five
REHAB26 subjects no exact subject-level test can reach $p<0.05$ (sign-flip minimum $2/32$), so these intervals, as for
six KERAAL patients, are approximate and may be too narrow; asterisks mark differences that also pass Holm correction
within a table.

\subsection{Card synthesis as a plug-in}
\label{sec:plugin_results}
Table~\ref{tab:main} reports all eleven classifiers on REHAB26. With cards, MotionBERT reaches 0.644 (LOSO) and 0.616
(cross-view), best overall in both protocols, improving over its baseline by 0.025 [$+$0.017, $+$0.032] and 0.025
[$+$0.015, $+$0.036]. It beats all seven published models without cards by 0.068 to 0.137 under LOSO (strongest:
DisjointCNN at 0.575) and by 0.072 to 0.153 across views, and still leads by at least 0.040 when those models also use
cards. Card synthesis significantly improves eight of eleven classifiers in both protocols: CTR-GCN ($+$0.026,
$+$0.040), MotionBERT, random forest ($+$0.017, $+$0.024) and five of seven Rehab-Pile models ($+$0.018 to $+$0.048);
LITEMV, ConvTran and ST-GCN do not clear zero in both. After Holm correction, six remain significant in both protocols;
20 of 22 differences are positive. Random-forest gains show the benefit is not tied to deep networks, and it persists
across a $\ge$15$^\circ$ viewpoint shift. Single-model CIs are wide (Table~S7), whereas paired differences are tight
because both models are judged on the same subjects. Macro F1 (Table~S8) confirms gains for the three backbones and
random forest ($+$0.002 to $+$0.038) with MotionBERT on top, but not for Rehab-Pile ($-$0.028 to $+$0.010): cards lift
error recall while causing more false alarms on the five-times-larger correct class (Section~\ref{sec:pererror}),
lowering precision and macro F1 without class-balanced loss.

\subsection{What the gain comes from}
\label{sec:controls}
\begin{table}[t]
\centering
\caption{Controls and cost on REHAB26. Top: balanced accuracy with shuffled synthetic labels (Shuffled), generic EGPA
errors as an auxiliary training class ignored at inference (EGPA), or matched training steps without synthesis (Steps);
RF: random forest; $^{*}$: cards significantly higher after Holm correction (Table~S9; text values unrounded). Bottom:
$\rho$, training factor and unchanged inference cost (batch 1, GPU; $^{c}$~CPU with features).}
\label{tab:ablation}
\footnotesize
\renewcommand{\arraystretch}{1.04}
\setlength{\tabcolsep}{2pt}
\begin{tabular*}{\columnwidth}{@{\extracolsep{\fill}}lccccc@{}}
\toprule
Classifier & Original & Shuffled & EGPA & Steps & Cards \\
\midrule
\multicolumn{6}{@{}l}{\emph{Leave-one-subject-out (LOSO)}} \\
ST-GCN & 0.571 & 0.568 & 0.563$^{*}$ & \textbf{0.583} & 0.582 \\
CTR-GCN & 0.560 & 0.565$^{*}$ & 0.569 & 0.569 & \textbf{0.586} \\
MotionBERT & 0.619 & 0.618 & 0.627$^{*}$ & 0.623$^{*}$ & \textbf{0.644} \\
RF & 0.565 & 0.547$^{*}$ & 0.578 & 0.558$^{*}$ & \textbf{0.581} \\
\midrule
\multicolumn{6}{@{}l}{\emph{Cross-view}} \\
ST-GCN & 0.519 & 0.497 & 0.514 & 0.533 & \textbf{0.535} \\
CTR-GCN & 0.490 & 0.499 & 0.494 & 0.510 & \textbf{0.530} \\
MotionBERT & 0.591 & 0.574$^{*}$ & 0.594 & 0.599 & \textbf{0.616} \\
RF & 0.525 & 0.506$^{*}$ & 0.539 & 0.520$^{*}$ & \textbf{0.549} \\
\bottomrule
\end{tabular*}

\vspace{4pt}
\begin{tabular*}{\columnwidth}{@{\extracolsep{\fill}}lccccc@{}}
\toprule
Classifier & $\rho$ & Train ($\times$) & Params (M) & GFLOPs & ms/seq \\
\midrule
ST-GCN & 4 & $\times$3.6 & 3.1 & 4.7 & 7.4 \\
CTR-GCN & 2 & $\times$2.1 & 1.4 & 2.4 & 28.6 \\
MotionBERT & 0.5 & $\times$1.3 & 60.3 & 238.1 & 15.7 \\
RF & 0.5 & $\times$2.2 & -- & -- & 73$^{c}$ \\
\bottomrule
\end{tabular*}
\end{table}
Three controls in Table~\ref{tab:ablation} hold the classifier and added sample budget fixed. Shuffling synthetic error
labels removes the gain: MotionBERT with cards beats Shuffled by 0.025 [$+$0.005, $+$0.040] (LOSO) and 0.042 [$+$0.031,
$+$0.058] (cross-view), showing models learn specific errors rather than generic abnormality. Generic EGPA-style
perturbations \cite{egpa} help less (cards higher by 0.016 [$+$0.004, $+$0.027] and 0.021 [$+$0.005, $+$0.039]), and
matching training steps without synthesis also trails (0.020 [$+$0.011, $+$0.032] and 0.017 [$+$0.002, $+$0.034]).
CTR-GCN and random forest mirror this edge against Shuffled, while CTR-GCN vs.\ Steps and RF vs.\ EGPA give positive
means whose CIs cross zero (Table~S9). ST-GCN is the exception: matched steps equal cards ($-$0.001 [$-$0.015, $+$0.012]
and $+$0.002 [$-$0.014, $+$0.014]), so its gain comes from longer training. Nine of the 24 differences in
Table~\ref{tab:ablation} survive Holm correction. Likewise, replacing card texts with plain
class names in the card-text head (REHAB26, CTR-GCN, LOSO) does not hurt accuracy ($+$0.005 [$+$0.001, $+$0.010];
Table~S12), confirming execution rather than wording drives gains. Synthesis costs 0.3\,ms per sample and scales
training time by 1.3 to 3.6, with zero inference overhead (Table~\ref{tab:ablation}, bottom).

\subsection{Error detection without real error labels}
\label{sec:zeroshot}
\begin{table}[t]
\centering
\caption{Error detection on six KERAAL patients (binary balanced accuracy). Instructed: original head trained on
volunteers' simulated errors. Cards: card-text head trained on correct repetitions and cards alone, with no real error
labels. $\Delta$: cards minus instructed (paired 95\% CI); right: cards-only AUROC.}
\label{tab:zeroshot}
\scriptsize
\renewcommand{\arraystretch}{1.08}
\setlength{\tabcolsep}{1.5pt}
\begin{tabular*}{\columnwidth}{@{\extracolsep{\fill}}lcccc@{}}
\toprule
Backbone & Instructed & Cards & $\Delta$ [95\% CI] & Cards AUROC [95\% CI] \\
\midrule
CTR-GCN & 0.728 & 0.760 & $+$0.032\,{\scriptsize [$-$0.043, $+$0.117]} & 0.830\,{\scriptsize [0.725, 0.903]} \\
ST-GCN & 0.719 & 0.749 & $+$0.029\,{\scriptsize [$-$0.058, $+$0.102]} & 0.819\,{\scriptsize [0.645, 0.912]} \\
MotionBERT & 0.668 & 0.628 & $-$0.040\,{\scriptsize [$-$0.148, $+$0.107]} & 0.722\,{\scriptsize [0.578, 0.834]} \\
\bottomrule
\end{tabular*}
\end{table}
Can cards replace instructed error recordings when testing on real patients? Table~\ref{tab:zeroshot} compares the
original head trained on healthy volunteers' simulated errors against the card-text head trained solely on healthy
correct repetitions and card synthesis, with no real error labels. On the six KERAAL patients, cards-only CTR-GCN
reaches 0.760 binary balanced accuracy and 0.830 AUROC [0.725, 0.903] vs.\ 0.728 with instructed errors; ST-GCN is
similar (0.749, AUROC 0.819), while MotionBERT trails under both regimes. All paired CIs cross zero ($+$0.032 [$-$0.043,
$+$0.117] for CTR-GCN), so cards match instructed recordings for detection rather than surpassing them.
\textbf{Limitation:} multi-class error naming does not transfer as well to patients. Adding cards to healthy
simulations lowers four-class balanced accuracy on KERAAL patients by 0.078 to 0.161 across deep backbones and gives no
gain on held-out TRSP stroke survivors (Table~S10), likely because patients deviate less sharply and cleanly than
volunteers acting on cue.

\subsection{Which errors benefit}
\label{sec:pererror}
\begin{figure}[t]
\centering
\includegraphics[width=0.87\columnwidth]{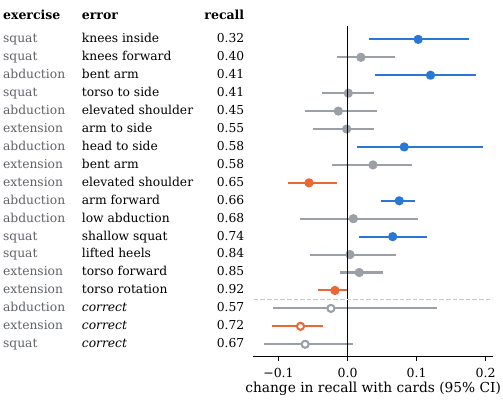}
\caption{Per-error recall shift with cards for MotionBERT on REHAB26 (LOSO), with 95\% bootstrap CIs (blue: $>0$;
orange: $<0$; grey: includes 0). Sorted hardest to easiest by baseline recall without cards (``recall''); open circles:
correct class.}
\label{fig:pererror}
\end{figure}
In a post-hoc per-class analysis of test predictions, Fig.~\ref{fig:pererror} shows recall shifts for MotionBERT. Cards
raise recall mainly on missed errors such as bent arm in arm abduction (0.41 to 0.53) and knees inside in squat (0.32
to 0.42), while easy errors barely change. All four core classifiers match this pattern: errors below 0.6 baseline
recall gain $+$0.016 to $+$0.049 on average vs.\ $-$0.017 to $+$0.021 for easier ones; across all 60 (classifier,
exercise-error) entries, 13 rise and 7 fall excluding zero (Table~S11). The trade-off is lower correct-class recall,
dropping up to 0.068 (MotionBERT, shoulder extension) and 0.066 (RF), as classifiers flag more borderline correct
repetitions as erroneous.

\subsection{Synthetic and real errors}
\label{sec:synthreal}
\begin{figure}[t]
\centering
\definecolor{cTag}{HTML}{5F6368}
\begin{tikzpicture}
\node[inner sep=0pt, anchor=south west] (sr) at (0,0)
  {\includegraphics[width=0.56\columnwidth, trim=80bp 13bp 11bp 16bp, clip]{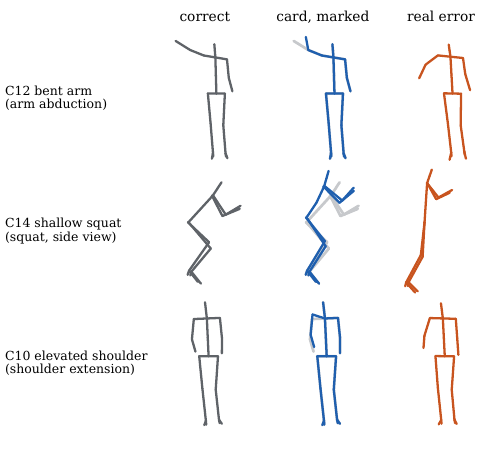}};
\node[anchor=south, font=\footnotesize, inner sep=0pt]
  at ($(sr.north west)!0.15!(sr.north east)+(0,3pt)$) {correct};
\node[anchor=south, font=\footnotesize, inner sep=0pt]
  at ($(sr.north west)!0.52!(sr.north east)+(0,3pt)$) {card, marked};
\node[anchor=south, font=\footnotesize, inner sep=0pt]
  at ($(sr.north west)!0.88!(sr.north east)+(0,3pt)$) {real error};
\node[anchor=east, align=left, font=\footnotesize, inner sep=0pt, text width=0.41\columnwidth]
  at ($(sr.south west)!0.84!(sr.north west)+(-4pt,0)$)
  {\textbf{C12} bent arm\\(arm abduction)\\[-1pt]\textit{\color{cTag}\scriptsize angle operator}};
\node[anchor=east, align=left, font=\footnotesize, inner sep=0pt, text width=0.41\columnwidth]
  at ($(sr.south west)!0.50!(sr.north west)+(-4pt,0)$)
  {\textbf{C14} shallow squat\\(squat, side view)\\[-1pt]\textit{\color{cTag}\scriptsize ratio operator}};
\node[anchor=east, align=left, font=\footnotesize, inner sep=0pt, text width=0.41\columnwidth]
  at ($(sr.south west)!0.17!(sr.north west)+(-4pt,0)$)
  {\textbf{C10} elevated shoulder\\(shoulder extension)\\[-1pt]\textit{\color{cTag}\scriptsize distance operator}};
\end{tikzpicture}
\caption{Synthetic vs.\ real errors across operator types (REHAB26, one training subject). Left: correct peak; middle:
card at marked midpoint (grey: source); right: real clip of same person and label at peak error (front view, squat in
side view).}
\label{fig:synthreal}
\end{figure}
How closely do synthetic errors match real recordings? Fig.~\ref{fig:synthreal} pairs one card of each operator type
beside a real clip of the same person and label. Both move the same segment yet differ in amplitude and timing: the
real shallow squat barely bends the knees, staying far shallower than the card's marked target of half the person's
normal depth; the real bent arm bends downward while the arm is still low, whereas the card flexes it upward near peak
abduction; and elevated shoulder is subtle in the real clip, which is the one of the three whose recall dropped with
cards (Fig.~\ref{fig:pererror}). This kinematic gap also appears when an error is withheld completely from real
training (CTR-GCN card-text head, REHAB26 LOSO; Table~S12): card descriptions alone yield 0.000 mean recall, whereas
card synthesis recovers 0.071 on average (up to 0.261 on low abduction and 0.184 on torso rotation, against 0.524 with
real examples), while five of the fifteen errors, including elevated shoulder in both exercises, stay at 0.000.
Calibrating card magnitudes and timing against a few annotated real repetitions could narrow both gaps.

\section{Conclusion}
\label{sec:conclusion}
ClinCards turns written clinical error descriptions into executable, auditable training data for rehabilitation
exercise assessment. Used as a training-time plug-in, it improved eight of eleven skeleton classifiers on REHAB26
(six surviving Holm correction in both protocols), including five of seven published rehabilitation models, and
reached the highest balanced accuracy overall with MotionBERT while leaving model size and inference speed untouched.
Controls tied these gains to executing the clinical cards rather than longer training, generic perturbations or text
wording, and per-class analysis showed the lift concentrates on the hardest errors. Without any real error labels,
cards alone matched instructed volunteer recordings for binary error detection on KERAAL patients.

Three practical limits remain: multi-class error naming does not yet transfer to clinical patients, synthetic errors
raise false alarms on borderline correct repetitions, and purely hand-authored magnitudes still miss subtle real
deviations. Adjusting decision thresholds or correct-class weights to curb false alarms, and calibrating card
magnitudes and timing from a small set of annotated patient clips, are direct next steps towards clinical deployment.

\begin{acknowledgments}
The authors acknowledge the use of resources provided by the Isambard-AI National AI Research Resource (AIRR)~\cite{isambardai}. Isambard-AI is operated by the University of Bristol and is funded by the UK Government's Department for Business, Innovation, Science and Trade (DBIST) via UK Research and Innovation; and the Science and Technology Facilities Council [ST/AIRR/I-A-I/1023].
\end{acknowledgments}

\bibliographystyle{IEEEtran}
\bibliography{refs}

\clearpage
\setcounter{section}{0}\setcounter{subsection}{0}\setcounter{table}{0}\setcounter{figure}{0}\setcounter{equation}{0}
\renewcommand{\thetable}{S\arabic{table}}
\renewcommand{\thesection}{S\arabic{section}}
\renewcommand{\thesectiondis}{S\arabic{section}.}
\renewcommand{\theequation}{S\arabic{equation}}
\renewcommand{\theHtable}{S\arabic{table}}
\renewcommand{\theHsection}{S\arabic{section}}
\renewcommand{\theHequation}{S\arabic{equation}}
\raggedbottom
\setcounter{dbltopnumber}{3}
\renewcommand{\dbltopfraction}{0.85}
\renewcommand{\dblfloatpagefraction}{0.6}
\renewcommand{\topfraction}{0.85}
\renewcommand{\textfraction}{0.1}
\twocolumn[{\centering\Large\bfseries Supplementary Material\par\vspace{1.4em}}]

\section{Videos of executed cards}
\label{supp:sec:videos}
\begin{table*}[!t]
\centering
\caption{The video clips to be released with the code (file name = card and exercise): card, REHAB26 label, view and the two
synthesised magnitudes (ratio cards: target as a percentage of the person's own movement amplitude; --: mild level
not used in this fold).}
\label{supp:tab:clips}
\footnotesize
\setlength{\tabcolsep}{5pt}
\begin{tabular}{llllrr}
\toprule
File & Card & Label & View & Mild & Marked \\
\midrule
\texttt{C09\_arm\_abduction.mp4} & Arm drifts forward during abduction & \texttt{ERR\_ARM\_FORWARD} & side & 37.5$^\circ$ & 60.0$^\circ$ \\
\texttt{C10\_arm\_abduction.mp4} & Shoulder elevation (shrug) & \texttt{ERR\_ELEVATED\_SHOULDER} & front & -- & 5.5\,cm \\
\texttt{C10\_shoulder\_extension.mp4} & Shoulder elevation (shrug) & \texttt{ERR\_ELEVATED\_SHOULDER} & front & -- & 5.5\,cm \\
\texttt{C11\_arm\_abduction.mp4} & Head tilted to the side & \texttt{ERR\_HEAD\_TO\_SIDE} & front & -- & 27.5$^\circ$ \\
\texttt{C12\_arm\_abduction.mp4} & Elbow bent when it should be straight & \texttt{ERR\_BENT\_ARM} & front & 41.2$^\circ$ & 67.5$^\circ$ \\
\texttt{C12\_shoulder\_extension.mp4} & Elbow bent when it should be straight & \texttt{ERR\_BENT\_ARM} & side & 41.2$^\circ$ & 67.5$^\circ$ \\
\texttt{C13\_squat.mp4} & Knees collapse inward & \texttt{ERR\_KNEES\_INSIDE} & front & 4.5\,cm & 9.0\,cm \\
\texttt{C14\_squat.mp4} & Squat too shallow & \texttt{ERR\_SHALLOW\_SQUAT} & side & 73\% & 50\% \\
\texttt{C15\_squat.mp4} & Knees travel past the toes & \texttt{ERR\_KNEES\_FORWARD} & side & 5.5\,cm & 9.5\,cm \\
\texttt{C16\_squat.mp4} & Heels lift off the floor & \texttt{ERR\_LIFTED\_HEELS} & side & 3.0\,cm & 6.0\,cm \\
\texttt{C17\_shoulder\_extension.mp4} & Trunk forward lean & \texttt{ERR\_TORSO\_FORWARD} & side & 15.0$^\circ$ & 30.0$^\circ$ \\
\texttt{C18\_shoulder\_extension.mp4} & Compensatory trunk rotation & \texttt{ERR\_TORSO\_ROTATION} & oblique & 16.0$^\circ$ & 30.0$^\circ$ \\
\texttt{C19\_shoulder\_extension.mp4} & Arm drifts outward during extension & \texttt{ERR\_ARM\_TO\_SIDE} & front & 20.0$^\circ$ & 35.0$^\circ$ \\
\texttt{C20\_squat.mp4} & Trunk leans sideways in the squat & \texttt{ERR\_TORSO\_TO\_SIDE} & front & 8.5$^\circ$ & 18.5$^\circ$ \\
\texttt{C21\_arm\_abduction.mp4} & Insufficient arm abduction & \texttt{ERR\_LOW\_ABDUCTION} & front & 80\% & 62\% \\
\bottomrule
\end{tabular}
\end{table*}

The videos, which will be released with the cards and code upon acceptance, hold one clip for every binding of a REHAB26 card to an exercise (15 clips; two cards
cover two exercises; Table~\ref{supp:tab:clips}). Each clip plays one repetition twice and shows four synchronised skeletons
of the same person (one of the four training persons of the first leave-one-subject-out fold, frontal camera): the
correct source repetition; the card executed at the middle of its mild range; the card executed at the middle of its
marked range; and a real repetition of the same person with the label that the card is bound to. Synthesis follows the
training path of the paper (the cards, the per-fold calibration of the mild range and the kinematic editor), with the
card's phase window fixed and no jitter, so each clip shows a typical training sample rather than a selected one.
Segments moved by the card are drawn in blue over a grey shadow of the source; a time bar shows the temporal envelope
$e(\tau)$, and frames with $e>0.5$ form the frame mask. The real repetition keeps its own timing, and REHAB26 does not
annotate its error frames. In this fold the calibration found the mild ranges of C10 and C11 inside the normal
variation of the training persons (Table~\ref{supp:tab:calib}), so these two cards are synthesised at the marked level only
and their mild panel is empty. The view (front, side or oblique) is chosen per card to show the plane of the error. The
skeletons come from REHAB26-ViewAngles (Zenodo, doi:10.5281/zenodo.23018128, CC BY-NC 4.0), MediaPipe 3D joints as
distributed, mapped to the 21-joint layout of the paper; no image of a person is shown.

\section{The error cards}
\label{supp:sec:cards}
\begin{table*}[!t]
\centering
\caption{The 21 error cards: segment and type of motion, mild and marked magnitude ranges (degrees, centimetres, or a fraction of the person's own amplitude for cards without a unit), phase window and temporal profile, and the dataset labels each card is bound to. Coupled changes, plain-language descriptions and the errors not to be confused with are part of each card but omitted here for space.}
\label{supp:tab:cards}
\scriptsize
\setlength{\tabcolsep}{3pt}
\begin{tabular}{lllcccl}
\toprule
Card & Name & Where & Mild & Marked & When & Bound labels \\
\midrule
C01 & Insufficient arm elevation & upper arm, flexion & 0.75--0.85 & 0.5--0.75 & 0.15--0.9, plateau & \makecell[l]{KERAAL torso rotation: E1\\KERAAL hiding face: E1} \\
C02 & Insufficient trunk rotation & trunk, axial rotation & 0.65--0.8 & 0.35--0.65 & 0.15--0.8, plateau & \makecell[l]{KERAAL torso rotation: E2} \\
C03 & Trunk lateral lean & trunk, lateral flexion & 5--15$^\circ$ & 15--35$^\circ$ & 0.15--0.8, plateau & \makecell[l]{KERAAL torso rotation: E3} \\
C04 & Lower arm away from the body & upper arm, abduction & 15--30$^\circ$ & 30--60$^\circ$ & 0.15--0.85, plateau & \makecell[l]{KERAAL flank stretch: E1} \\
C05 & Insufficient side bend & trunk, lateral flexion & 0.5--0.65 & 0.2--0.5 & 0.15--0.85, plateau & \makecell[l]{KERAAL flank stretch: E2} \\
C06 & Overhead arm not bent & forearm, flexion & 12--20$^\circ$ & 20--35$^\circ$ & 0.15--0.9, plateau & \makecell[l]{KERAAL flank stretch: E3} \\
C07 & Arms not spread enough & upper arm, horizontal abduction & 0.7--0.85 & 0.35--0.7 & 0.15--0.75, plateau & \makecell[l]{KERAAL hiding face: E2} \\
C08 & Arms straightened when opening & forearm, flexion & 8--15$^\circ$ & 15--30$^\circ$ & 0.15--0.75, plateau & \makecell[l]{KERAAL hiding face: E3} \\
C09 & Arm drifts forward during abduction & upper arm, horizontal flexion & 30--45$^\circ$ & 45--75$^\circ$ & 0.2--0.85, ramp & \makecell[l]{REHAB26 arm abduction: arm forward} \\
C10 & Shoulder elevation (shrug) & shoulder girdle, elevation & 2.5--4\,cm & 4--7\,cm & 0.25--0.85, ramp & \makecell[l]{REHAB26 arm abduction: elevated shoulder\\REHAB26 shoulder extension: elevated shoulder\\TRSP reaching: shoulder elevation} \\
C11 & Head tilted to the side & head neck, lateral flexion & 10--20$^\circ$ & 20--35$^\circ$ & 0.2--0.85, ramp & \makecell[l]{REHAB26 arm abduction: head to side} \\
C12 & Elbow bent when it should be straight & forearm, flexion & 25--45$^\circ$ & 45--90$^\circ$ & 0.1--0.95, ramp & \makecell[l]{REHAB26 arm abduction: bent arm\\REHAB26 shoulder extension: bent arm} \\
C13 & Knees collapse inward & thigh, adduction & 3--6\,cm & 6--12\,cm & 0.3--0.75, peak & \makecell[l]{REHAB26 squat: knees inside} \\
C14 & Squat too shallow & thigh, flexion & 0.65--0.8 & 0.35--0.65 & 0.3--0.7, peak & \makecell[l]{REHAB26 squat: shallow squat} \\
C15 & Knees travel past the toes & shank, dorsiflexion & 4--7\,cm & 7--12\,cm & 0.3--0.75, peak & \makecell[l]{REHAB26 squat: knees forward} \\
C16 & Heels lift off the floor & foot, plantarflexion & 2--4\,cm & 4--8\,cm & 0.3--0.75, peak & \makecell[l]{REHAB26 squat: lifted heels} \\
C17 & Trunk forward lean & trunk, flexion & 10--20$^\circ$ & 20--40$^\circ$ & 0.2--0.85, ramp & \makecell[l]{REHAB26 shoulder extension: torso forward\\TRSP reaching: lean forward} \\
C18 & Compensatory trunk rotation & trunk, axial rotation & 12--20$^\circ$ & 20--40$^\circ$ & 0.2--0.85, ramp & \makecell[l]{REHAB26 shoulder extension: torso rotation\\TRSP reaching: trunk rotation} \\
C19 & Arm drifts outward during extension & upper arm, abduction & 15--25$^\circ$ & 25--45$^\circ$ & 0.2--0.85, ramp & \makecell[l]{REHAB26 shoulder extension: arm to side} \\
C20 & Trunk leans sideways in the squat & trunk, lateral flexion & 5--12$^\circ$ & 12--25$^\circ$ & 0.3--0.7, peak & \makecell[l]{REHAB26 squat: torso to side} \\
C21 & Insufficient arm abduction & upper arm, abduction & 0.75--0.85 & 0.5--0.75 & 0--1, plateau & \makecell[l]{REHAB26 arm abduction: low abduction} \\
\bottomrule
\end{tabular}
\end{table*}

Each card fills one template: the dataset labels it is bound to; the body segment and type of motion (where); a mild
and a marked magnitude range with a severity rule in plain words (how much); a phase window of the repetition and a
temporal profile (when); the coupled changes of other segments (with what); a plain-language description in English
and Chinese; and the cards it must not be confused with. A rehabilitation specialist in training wrote the cards from
clinical knowledge and the written error definitions of the datasets. The only recordings consulted were those of the
KERAAL volunteers who simulate each error, our development data. The cards and the calibration rule of Section~\ref{supp:sec:synthesis} were frozen before any test run. Note that in the
KERAAL dataset paper, the third error of hiding face repeats the wording of the first error (arms not raised enough);
card C08 interprets this error as the arms straightening while opening, matching the development clips. Table~\ref{supp:tab:cards} lists all 21 cards.

\section{Synthesis details}
\label{supp:sec:synthesis}
\begin{table*}[!t]
\centering
\caption{How the kinematic editor executes each card ($m$: the drawn magnitude, applied in proportion to the temporal envelope). Every operator moves joints only by rigid rotations or translations of joint subtrees and by two-bone inverse kinematics of the legs, so bone lengths stay fixed and the feet stay in place.}
\label{supp:tab:operators}
\scriptsize
\renewcommand{\arraystretch}{0.91}
\setlength{\tabcolsep}{3pt}
\begin{tabular}{llc>{\raggedright\arraybackslash}p{11.6cm}}
\toprule
Card & Name & Type & Execution \\
\midrule
C01 & Insufficient arm elevation & ratio & Upper-arm elevation, measured from the hanging position, shrunk: each arm is turned straight down towards the vertical, frame by frame; the elbow angle is kept. \\
C02 & Insufficient trunk rotation & ratio & Axial trunk rotation (shoulder line against hip line) shrunk towards its start value. \\
C03 & Trunk lateral lean & angle & Spinal side bend (lumbar and thoracic levels) up to a hip-tilt threshold; beyond it the upper body tilts with the pelvis about the hips and the pelvis moves to the opposite side; hanging arms keep their orientation. \\
C04 & Lower arm away from the body & angle & The lower (non-overhead) arm, chosen frame by frame, turns away from the body about the shoulder; the turn stops at the horizontal. \\
C05 & Insufficient side bend & ratio & Lateral trunk flexion shrunk towards its start value; the sideways shift of the pelvis shrinks by the same factor. \\
C06 & Overhead arm not bent & angle & The elbow of the overhead arm is extended by up to $m$ and keeps at least 10$^\circ$ of flexion. \\
C07 & Arms not spread enough & ratio & Horizontal opening of both raised upper arms shrunk, measured from their closed raised position. \\
C08 & Arms straightened when opening & angle & The elbows straighten by up to $m$ in proportion to the opening of each upper arm, so the closed hands-to-face position keeps its flexion. \\
C09 & Arm drifts forward during abduction & angle & The abduction plane of the moving arm turns forward about the vertical through the shoulder until it lies $m$ in front of the frontal plane (only the missing part is added); weight 0 below 30$^\circ$ of elevation and 1 from 60$^\circ$. \\
C10 & Shoulder elevation (shrug) & distance & The shoulder joint rotates about the thorax in the frontal plane until it is $m$ higher; elbow and wrist move with it (TRSP: the hand keeps its path). \\
C11 & Head tilted to the side & angle & The head rotates about the neck in the frontal plane, to either side. \\
C12 & Elbow bent when it should be straight & angle & The elbow of the arm that should stay straight is flexed to $m$ (an absolute target; only the missing flexion is added). \\
C13 & Knees collapse inward & distance & Thigh and shank rotate about the hip--ankle axis until the knee is $m$ more medial; the ankle stays fixed. \\
C14 & Squat too shallow & ratio & The pelvis descent is scaled with the upper body carried along and the knees re-solved, feet fixed; the forward lean of the trunk shrinks by the same factor. \\
C15 & Knees travel past the toes & distance & Each shank rotates forward about its ankle until the knee is $m$ further forward; the pelvis and upper body move by the smallest translation that restores the thigh length. \\
C16 & Heels lift off the floor & distance & The foot rotates about the toe until the heel is $m$ higher; everything above the ankles is lifted and the knees are re-solved. \\
C17 & Trunk forward lean & angle & The upper body flexes forward from the hips (lumbar and thoracic levels); standing, the pelvis moves back and the knees are re-solved; seated (TRSP), the pelvis stays and the hand keeps its path. \\
C18 & Compensatory trunk rotation & angle & The upper body rotates about the vertical through the pelvis with the moving arm: the shoulder goes back in shoulder extension and towards the hand in reaching (TRSP: the hand keeps its path). \\
C19 & Arm drifts outward during extension & angle & The arm turns outward from the sagittal plane about the vertical through the shoulder; the deviation never exceeds the extension angle at the same moment. \\
C20 & Trunk leans sideways in the squat & angle & The shoulders lean sideways over the pelvis, either as a hip shift (pelvis to one side, shoulders over the feet) or as a weight shift (trunk to one side, pelvis 3--8\,cm to the same side); knees re-solved. \\
C21 & Insufficient arm abduction & ratio & Upper-arm elevation of the moving arm shrunk, as in C01. \\
\bottomrule
\end{tabular}
\end{table*}

\textbf{Temporal envelope.} With the phase window $[\tau_0,\tau_1]$ of width $w=\tau_1-\tau_0$ and the smooth step
$s(u)=\bar u^{2}(3-2\bar u)$, $\bar u=\min(\max(u,0),1)$, the three profiles of the cards are
\begin{align}
\text{plateau } (9\text{ cards}):\;& e(\tau)=s\!\left(\tfrac{\tau-\tau_0}{0.1\,w}\right)s\!\left(\tfrac{\tau_1-\tau}{0.1\,w}\right),\\
\text{ramp } (7\text{ cards}):\;& e(\tau)=s\!\left(\tfrac{\tau-\tau_0}{0.4\,w}\right)s\!\left(\tfrac{\tau_1-\tau}{0.1\,w}\right),\\
\text{peak } (5\text{ cards}):\;& e(\tau)=\tfrac12-\tfrac12\cos\!\left(\tfrac{2\pi(\tau-\tau_0)}{w}\right)
\end{align}
for $\tau_0\le\tau\le\tau_1$ (the peak is 0 outside the window). A ramp builds the error up slowly and releases it
quickly; a peak suits errors at the bottom of a squat.

\begin{table*}[!t]
\centering
\caption{Per-fold calibration of the mild range on REHAB26: 90th percentile $Q_{0.9}$ of each card's natural quantity over the correct repetitions of the fold's training subjects (360 to 1,338 repetitions), folds 1 to 5 of both protocols. Plain: below the card's mild lower bound, no change; bold: becomes the new lower bound; $^{*}$: reaches the mild upper bound, so the card is synthesised at the marked level only in that fold. No card reached its marked upper bound, so no card was dropped.}
\label{supp:tab:calib}
\footnotesize
\renewcommand{\arraystretch}{0.93}
\setlength{\tabcolsep}{5pt}
\begin{tabular}{lllcccccccccc}
\toprule
& & & \multicolumn{5}{c}{Leave one subject out} & \multicolumn{5}{c}{Cross-view} \\
\cmidrule(lr){4-8}\cmidrule(lr){9-13}
Card & Quantity & Mild & 1 & 2 & 3 & 4 & 5 & 1 & 2 & 3 & 4 & 5 \\
\midrule
C09 & plane angle & 30--45$^\circ$ & 14.5 & 12.7 & 13.3 & 13.8 & 14.6 & 16.2 & 13.4 & 15.1 & 15.3 & 16.8 \\
C10 & shoulder rise & 2.5--4\,cm & \textbf{4.6}$^{*}$ & \textbf{4.6}$^{*}$ & \textbf{4.1}$^{*}$ & \textbf{3.9} & \textbf{4.6}$^{*}$ & \textbf{4.6}$^{*}$ & \textbf{4.6}$^{*}$ & \textbf{3.8} & \textbf{3.5} & \textbf{4.7}$^{*}$ \\
C11 & head tilt & 10--20$^\circ$ & \textbf{28.0}$^{*}$ & \textbf{28.0}$^{*}$ & \textbf{26.2}$^{*}$ & \textbf{26.4}$^{*}$ & \textbf{27.9}$^{*}$ & \textbf{26.5}$^{*}$ & \textbf{26.8}$^{*}$ & \textbf{24.1}$^{*}$ & \textbf{24.3}$^{*}$ & \textbf{26.8}$^{*}$ \\
C12 & elbow flexion & 25--45$^\circ$ & \textbf{37.4} & \textbf{36.9} & \textbf{37.5} & \textbf{37.0} & \textbf{36.5} & \textbf{37.6} & \textbf{36.8} & \textbf{37.4} & \textbf{37.5} & \textbf{36.6} \\
C13 & knee offset & 3--6\,cm & 2.5 & 2.6 & 2.6 & 2.5 & 1.9 & 2.5 & \textbf{3.0} & 2.9 & \textbf{3.0} & 1.9 \\
\bottomrule
\end{tabular}
\end{table*}

\textbf{Distance cards.} A distance card moves a target joint $k$ (shoulder, knee or heel) by $e(\tau)\,m$ along the
card's direction $\mathbf{d}_c$ (up, inwards or forwards):
\begin{equation}
\mathbf{d}_c^{\top}\big(\mathbf{x}'_{k,t}-\mathbf{x}_{k,t}\big)=e(\tau)\,m ,
\end{equation}
with $m$ converted from centimetres to body units by the person's torso length (median pelvis--thorax distance of the
recording). The editor finds the rotation angle that produces this displacement frame by frame and then moves the
dependent joints so that every bone keeps its length (Table~\ref{supp:tab:operators}).

\begin{table*}[!t]
\centering
\caption{Datasets and protocols. All splits are subject-wise; sources of synthetic errors are always correct repetitions of the fold's healthy training subjects (never a patient or a test subject).}
\label{supp:tab:datasets}
\scriptsize
\setlength{\tabcolsep}{3pt}
\begin{tabular}{l>{\raggedright\arraybackslash}p{2.7cm}>{\raggedright\arraybackslash}p{2.8cm}>{\raggedright\arraybackslash}p{1.9cm}>{\raggedright\arraybackslash}p{3.2cm}>{\raggedright\arraybackslash}p{4.4cm}}
\toprule
Dataset & Participants & Samples & Exercises & Labels & Protocols \\
\midrule
REHAB26 & 5 healthy adults; every error performed on instruction & 4,995 (1,665 repetitions $\times$ 3 cameras, body turned 0--90$^\circ$) & arm abduction, shoulder extension, squat & correct and 5 errors per exercise (13 distinct codes, 14 pooled classes); 828--834 correct and 165--168 per error and exercise & leave one subject out (5 folds, all cameras); cross-view: training recordings at $\le$45$^\circ$, test recordings of the held-out subject at $\ge$60$^\circ$ (5 folds) \\
\addlinespace[1.5pt]
KERAAL & 6 low-back-pain patients; 6 healthy volunteers; 3 healthy volunteers who simulate each error & patients 250 (222 labelled); volunteers 51 (45 labelled); simulating volunteers 540 & hiding face, flank stretch, torso rotation & correct and 3 errors per exercise (4 classes); repetitions labelled incomplete or motionless excluded & patient test: train on the healthy participants, test on the patients' labelled repetitions (Table~3 of the paper, Table~\ref{supp:tab:transfer}); leave one patient out with the other patients in training (Table~\ref{supp:tab:transfer}); development: the simulating volunteers, leave one out (Table~\ref{supp:tab:ratio}) \\
\addlinespace[1.5pt]
TRSP & 10 healthy volunteers who simulate compensations; 9 stroke survivors & 149 recordings (115 and 34), 70,845 frames & robot-assisted seated reaching, forward and side to side & every frame: none, shoulder elevation, trunk rotation, lean forward & each frame classified from the 31-frame window around it; leave one healthy volunteer out (training on the other volunteers); leave one survivor out, as published (training on the other survivors and all volunteers) \\
\bottomrule
\end{tabular}
\end{table*}

\textbf{Ratio cards.} A ratio card defines an excursion signal $\xi_t$: the arm elevation from the hanging position, the
trunk angle from its start value, the horizontal opening of the raised arms or the pelvis descent. The amplitude
$A(X)$ of a repetition is the 95th percentile of $\xi_t$ inside the error window ($e>0.5$), and $A_{\mathrm{ref}}$ is
the median amplitude of the same person's correct repetitions of the exercise in the fold's source pool (the pool
median if the person has fewer than three). The editor rescales
\begin{equation}
\xi'_t=\xi_t\,\big[1-(1-r)\,e(\tau)\big],\qquad r=\min\!\big(1,\;m\,A_{\mathrm{ref}}/A(X)\big),
\end{equation}
and a repetition with $r>0.98$, already at or below the target, is replaced by another repetition of the same exercise.
Table~\ref{supp:tab:operators} states how each of the 21 cards is executed.

\textbf{Per-fold calibration.} For the five cards whose quantity varies in correct movements, the natural quantity of
a repetition is: C09, the angle of the abduction plane in front of the frontal plane, median over the frames with an
arm elevation of at least 60$^\circ$; C10, the rise of the shoulder relative to the thorax from its starting height,
95th percentile, in centimetres; C11, the head tilt against the shoulder line relative to the start, 95th percentile of
its absolute value; C12, the elbow flexion, median inside the error window; C13, the largest medial offset of the knee
from the ankle inside the error window, in centimetres. For C10 and C13 the deviation from the person's median
repetition is used. Equation~(2) of the paper turns the 90th percentile over the fold's training subjects into the lower
bound of the mild range; Table~\ref{supp:tab:calib} gives the result for every fold of both REHAB26 protocols.

\section{Datasets and protocols}
\label{supp:sec:data}
Table~\ref{supp:tab:datasets} summarises the three datasets and the protocols of the paper. Skeletons of all datasets are
mapped to the canonical 21-joint layout of Section~3.3 of the paper. TRSP recordings are used under the dataset's terms
and are not redistributed.

\section{Implementation details}
\label{supp:sec:impl}
\begin{table*}[!t]
\centering
\caption{Choice of the synthesis ratio $\rho$ on the development split (KERAAL volunteers who simulate each error, leave one volunteer out; no test subject): four-class balanced accuracy, mean $\pm$ SD over seeds 0--2. Rule, fixed before the runs: the ratio in $\{0.5, 1, 2, 4\}$ with the highest mean, a smaller ratio preferred when it lies within 0.005 of it. Bold: chosen, used unchanged on every test protocol. RF: random forest.}
\label{supp:tab:ratio}
\footnotesize
\setlength{\tabcolsep}{8pt}
\begin{tabular}{lccccc}
\toprule
Classifier & $\rho=0$ & 0.5 & 1 & 2 & 4 \\
\midrule
ST-GCN & 0.541\,{\scriptsize$\pm$0.017} & 0.637\,{\scriptsize$\pm$0.009} & 0.650\,{\scriptsize$\pm$0.031} & 0.650\,{\scriptsize$\pm$0.004} & \textbf{0.680\,{\scriptsize$\pm$0.025}} \\
CTR-GCN & 0.540\,{\scriptsize$\pm$0.006} & 0.581\,{\scriptsize$\pm$0.015} & 0.605\,{\scriptsize$\pm$0.031} & \textbf{0.611\,{\scriptsize$\pm$0.020}} & 0.610\,{\scriptsize$\pm$0.014} \\
MotionBERT & 0.666\,{\scriptsize$\pm$0.015} & \textbf{0.709\,{\scriptsize$\pm$0.010}} & 0.698\,{\scriptsize$\pm$0.008} & 0.687\,{\scriptsize$\pm$0.012} & 0.694\,{\scriptsize$\pm$0.005} \\
RF & 0.640\,{\scriptsize$\pm$0.018} & \textbf{0.698\,{\scriptsize$\pm$0.001}} & 0.694\,{\scriptsize$\pm$0.008} & 0.701\,{\scriptsize$\pm$0.005} & 0.686\,{\scriptsize$\pm$0.008} \\
\bottomrule
\end{tabular}
\end{table*}

\begin{table*}[!t]
\centering
\caption{Multi-class balanced accuracy of the configurations of Table~1 of the paper (REHAB26, 14 classes): mean $\pm$ SD over five seeds (five runs for Rehab-Pile models) and the 95\% subject-level bootstrap interval of the seed mean. With five subjects these intervals of single configurations are wide and overlap; the paired differences in Table~1 are much narrower because both systems are evaluated on the same subjects.}
\label{supp:tab:balacc}
\scriptsize
\setlength{\tabcolsep}{4pt}
\begin{tabular}{lcccc}
\toprule
& \multicolumn{2}{c}{Leave one subject out} & \multicolumn{2}{c}{Cross-view} \\
\cmidrule(lr){2-3}\cmidrule(lr){4-5}
Classifier & Original & + Cards & Original & + Cards \\
\midrule
\multicolumn{5}{l}{\emph{Published rehabilitation models (Rehab-Pile), reproduced}} \\
FCN & 0.519\,{\scriptsize$\pm$0.009 [0.426, 0.600]} & 0.540\,{\scriptsize$\pm$0.005 [0.427, 0.636]} & 0.472\,{\scriptsize$\pm$0.016 [0.360, 0.564]} & 0.501\,{\scriptsize$\pm$0.005 [0.399, 0.593]} \\
LITEMV & 0.572\,{\scriptsize$\pm$0.005 [0.468, 0.650]} & 0.582\,{\scriptsize$\pm$0.007 [0.490, 0.650]} & 0.543\,{\scriptsize$\pm$0.007 [0.432, 0.619]} & 0.537\,{\scriptsize$\pm$0.006 [0.428, 0.627]} \\
GRU & 0.507\,{\scriptsize$\pm$0.008 [0.435, 0.567]} & 0.541\,{\scriptsize$\pm$0.006 [0.479, 0.603]} & 0.465\,{\scriptsize$\pm$0.010 [0.403, 0.522]} & 0.491\,{\scriptsize$\pm$0.007 [0.430, 0.550]} \\
DisjointCNN & 0.575\,{\scriptsize$\pm$0.005 [0.481, 0.658]} & 0.604\,{\scriptsize$\pm$0.002 [0.523, 0.680]} & 0.527\,{\scriptsize$\pm$0.008 [0.401, 0.622]} & 0.575\,{\scriptsize$\pm$0.008 [0.487, 0.654]} \\
ConvTran & 0.563\,{\scriptsize$\pm$0.009 [0.470, 0.640]} & 0.562\,{\scriptsize$\pm$0.008 [0.469, 0.646]} & 0.503\,{\scriptsize$\pm$0.013 [0.380, 0.598]} & 0.528\,{\scriptsize$\pm$0.007 [0.436, 0.616]} \\
VanTran & 0.507\,{\scriptsize$\pm$0.008 [0.444, 0.565]} & 0.529\,{\scriptsize$\pm$0.011 [0.462, 0.589]} & 0.463\,{\scriptsize$\pm$0.009 [0.404, 0.511]} & 0.481\,{\scriptsize$\pm$0.009 [0.415, 0.538]} \\
H-Inception & 0.544\,{\scriptsize$\pm$0.007 [0.440, 0.633]} & 0.575\,{\scriptsize$\pm$0.009 [0.476, 0.668]} & 0.495\,{\scriptsize$\pm$0.008 [0.389, 0.584]} & 0.538\,{\scriptsize$\pm$0.013 [0.432, 0.633]} \\
\midrule
\multicolumn{5}{l}{\emph{Skeleton backbones with their original classification heads}} \\
ST-GCN & 0.571\,{\scriptsize$\pm$0.007 [0.494, 0.631]} & 0.582\,{\scriptsize$\pm$0.007 [0.491, 0.657]} & 0.519\,{\scriptsize$\pm$0.007 [0.414, 0.596]} & 0.535\,{\scriptsize$\pm$0.011 [0.444, 0.601]} \\
CTR-GCN & 0.560\,{\scriptsize$\pm$0.008 [0.474, 0.632]} & 0.586\,{\scriptsize$\pm$0.002 [0.506, 0.668]} & 0.490\,{\scriptsize$\pm$0.014 [0.393, 0.569]} & 0.530\,{\scriptsize$\pm$0.013 [0.435, 0.620]} \\
MotionBERT & 0.619\,{\scriptsize$\pm$0.004 [0.530, 0.684]} & 0.644\,{\scriptsize$\pm$0.009 [0.560, 0.705]} & 0.591\,{\scriptsize$\pm$0.010 [0.505, 0.653]} & 0.616\,{\scriptsize$\pm$0.010 [0.525, 0.689]} \\
\midrule
\multicolumn{5}{l}{\emph{Joint-angle features with a random forest}} \\
Random forest & 0.565\,{\scriptsize$\pm$0.002 [0.457, 0.639]} & 0.581\,{\scriptsize$\pm$0.003 [0.485, 0.650]} & 0.525\,{\scriptsize$\pm$0.002 [0.415, 0.606]} & 0.549\,{\scriptsize$\pm$0.003 [0.452, 0.628]} \\
\bottomrule
\end{tabular}
\end{table*}
\begin{table*}[!t]
\centering
\caption{Macro F1 of the configurations of Table~1 of the paper, mean $\pm$ SD over five seeds; $\Delta$ = difference of the means (no paired interval computed for this metric). Bold: best per protocol.}
\label{supp:tab:macro}
\scriptsize
\setlength{\tabcolsep}{4pt}
\begin{tabular}{lcccccc}
\toprule
& \multicolumn{3}{c}{Leave one subject out} & \multicolumn{3}{c}{Cross-view} \\
\cmidrule(lr){2-4}\cmidrule(lr){5-7}
Classifier & Original & + Cards & $\Delta$ & Original & + Cards & $\Delta$ \\
\midrule
\multicolumn{7}{l}{\emph{Published rehabilitation models (Rehab-Pile), reproduced}} \\
FCN & 0.487\,{\scriptsize$\pm$0.008} & 0.483\,{\scriptsize$\pm$0.004} & $-$0.004 & 0.429\,{\scriptsize$\pm$0.016} & 0.416\,{\scriptsize$\pm$0.011} & $-$0.013 \\
LITEMV & 0.530\,{\scriptsize$\pm$0.007} & 0.525\,{\scriptsize$\pm$0.006} & $-$0.005 & 0.480\,{\scriptsize$\pm$0.012} & 0.452\,{\scriptsize$\pm$0.010} & $-$0.028 \\
GRU & 0.469\,{\scriptsize$\pm$0.009} & 0.478\,{\scriptsize$\pm$0.006} & $+$0.009 & 0.411\,{\scriptsize$\pm$0.010} & 0.404\,{\scriptsize$\pm$0.010} & $-$0.007 \\
DisjointCNN & 0.530\,{\scriptsize$\pm$0.005} & 0.540\,{\scriptsize$\pm$0.006} & $+$0.010 & 0.469\,{\scriptsize$\pm$0.010} & 0.472\,{\scriptsize$\pm$0.012} & $+$0.003 \\
ConvTran & 0.523\,{\scriptsize$\pm$0.013} & 0.510\,{\scriptsize$\pm$0.007} & $-$0.014 & 0.454\,{\scriptsize$\pm$0.014} & 0.450\,{\scriptsize$\pm$0.009} & $-$0.003 \\
VanTran & 0.473\,{\scriptsize$\pm$0.011} & 0.472\,{\scriptsize$\pm$0.007} & $-$0.001 & 0.412\,{\scriptsize$\pm$0.015} & 0.405\,{\scriptsize$\pm$0.006} & $-$0.007 \\
H-Inception & 0.502\,{\scriptsize$\pm$0.010} & 0.510\,{\scriptsize$\pm$0.009} & $+$0.008 & 0.442\,{\scriptsize$\pm$0.011} & 0.434\,{\scriptsize$\pm$0.011} & $-$0.009 \\
\midrule
\multicolumn{7}{l}{\emph{Skeleton backbones with their original classification heads}} \\
ST-GCN & 0.488\,{\scriptsize$\pm$0.006} & 0.526\,{\scriptsize$\pm$0.005} & $+$0.038 & 0.426\,{\scriptsize$\pm$0.007} & 0.457\,{\scriptsize$\pm$0.013} & $+$0.031 \\
CTR-GCN & 0.503\,{\scriptsize$\pm$0.006} & 0.534\,{\scriptsize$\pm$0.004} & $+$0.031 & 0.405\,{\scriptsize$\pm$0.014} & 0.433\,{\scriptsize$\pm$0.008} & $+$0.028 \\
MotionBERT & 0.577\,{\scriptsize$\pm$0.005} & \textbf{0.585\,{\scriptsize$\pm$0.007}} & $+$0.008 & 0.520\,{\scriptsize$\pm$0.008} & \textbf{0.533\,{\scriptsize$\pm$0.011}} & $+$0.013 \\
\midrule
\multicolumn{7}{l}{\emph{Joint-angle features with a random forest}} \\
Random forest & 0.531\,{\scriptsize$\pm$0.001} & 0.532\,{\scriptsize$\pm$0.003} & $+$0.002 & 0.464\,{\scriptsize$\pm$0.005} & 0.475\,{\scriptsize$\pm$0.002} & $+$0.011 \\
\bottomrule
\end{tabular}
\end{table*}
\begin{table*}[!t]
\centering
\caption{Paired differences of balanced accuracy between card synthesis and each control of Table~2 of the paper (cards minus control), with 95\% subject-level bootstrap intervals.}
\label{supp:tab:controls}
\footnotesize
\setlength{\tabcolsep}{8pt}
\begin{tabular}{lccc}
\toprule
Classifier & Cards $-$ Shuffled & Cards $-$ EGPA & Cards $-$ Steps \\
\midrule
\multicolumn{4}{l}{\emph{Leave one subject out}} \\
ST-GCN & $+$0.014\,{\scriptsize [$-$0.004, $+$0.033]} & $+$0.019\,{\scriptsize [$+$0.010, $+$0.028]} & $-$0.001\,{\scriptsize [$-$0.015, $+$0.012]} \\
CTR-GCN & $+$0.021\,{\scriptsize [$+$0.013, $+$0.032]} & $+$0.017\,{\scriptsize [$+$0.005, $+$0.028]} & $+$0.017\,{\scriptsize [$-$0.004, $+$0.039]} \\
MotionBERT & $+$0.025\,{\scriptsize [$+$0.005, $+$0.040]} & $+$0.016\,{\scriptsize [$+$0.004, $+$0.027]} & $+$0.020\,{\scriptsize [$+$0.011, $+$0.032]} \\
RF & $+$0.034\,{\scriptsize [$+$0.021, $+$0.048]} & $+$0.003\,{\scriptsize [$-$0.006, $+$0.019]} & $+$0.024\,{\scriptsize [$+$0.013, $+$0.037]} \\
\midrule
\multicolumn{4}{l}{\emph{Cross-view}} \\
ST-GCN & $+$0.038\,{\scriptsize [$+$0.002, $+$0.076]} & $+$0.021\,{\scriptsize [$+$0.002, $+$0.038]} & $+$0.002\,{\scriptsize [$-$0.014, $+$0.014]} \\
CTR-GCN & $+$0.031\,{\scriptsize [$+$0.002, $+$0.053]} & $+$0.036\,{\scriptsize [$+$0.006, $+$0.056]} & $+$0.020\,{\scriptsize [$-$0.007, $+$0.041]} \\
MotionBERT & $+$0.042\,{\scriptsize [$+$0.031, $+$0.058]} & $+$0.021\,{\scriptsize [$+$0.005, $+$0.039]} & $+$0.017\,{\scriptsize [$+$0.002, $+$0.034]} \\
RF & $+$0.044\,{\scriptsize [$+$0.030, $+$0.057]} & $+$0.010\,{\scriptsize [$-$0.006, $+$0.022]} & $+$0.030\,{\scriptsize [$+$0.016, $+$0.041]} \\
\bottomrule
\end{tabular}
\end{table*}
\begin{table*}[!t]
\centering
\caption{Card synthesis added to classifiers trained on recorded errors, evaluated on patients. Left, KERAAL: naming the error of the six patients' 222 labelled repetitions (four-class balanced accuracy), with training on the healthy participants (including the volunteers who simulate each error) or, leaving one patient out, on the healthy participants and the other five patients. Right, TRSP: frame-level macro F1 over none, shoulder elevation, trunk rotation and lean forward. $\Delta$: with cards minus original, paired, with its 95\% subject-level bootstrap interval. RF: random forest.}
\label{supp:tab:transfer}
\footnotesize
\setlength{\tabcolsep}{4pt}
\begin{tabular}[t]{lccc}
\toprule
Classifier & Original & + Cards & $\Delta$ [95\% CI] \\
\midrule
\multicolumn{4}{l}{\emph{KERAAL patients, training on healthy participants}} \\
ST-GCN & 0.545 & 0.466 & $-$0.078\,{\scriptsize [$-$0.138, $-$0.015]} \\
CTR-GCN & 0.547 & 0.386 & $-$0.161\,{\scriptsize [$-$0.229, $-$0.060]} \\
MotionBERT & 0.560 & 0.430 & $-$0.130\,{\scriptsize [$-$0.180, $-$0.060]} \\
RF & 0.530 & 0.525 & $-$0.005\,{\scriptsize [$-$0.040, $+$0.018]} \\
\midrule
\multicolumn{4}{l}{\emph{KERAAL patients, leave one patient out}} \\
ST-GCN & 0.515 & 0.499 & $-$0.016\,{\scriptsize [$-$0.065, $+$0.057]} \\
CTR-GCN & 0.539 & 0.459 & $-$0.081\,{\scriptsize [$-$0.129, $+$0.005]} \\
MotionBERT & 0.564 & 0.511 & $-$0.052\,{\scriptsize [$-$0.082, $+$0.012]} \\
RF & 0.438 & 0.448 & $+$0.010\,{\scriptsize [$-$0.009, $+$0.034]} \\
\bottomrule
\end{tabular}\hspace{1.5em}\begin{tabular}[t]{lccc}
\toprule
Classifier & Original & + Cards & $\Delta$ [95\% CI] \\
\midrule
\multicolumn{4}{l}{\emph{TRSP, healthy volunteers held out}} \\
ST-GCN & 0.574 & 0.556 & $-$0.017\,{\scriptsize [$-$0.048, $+$0.010]} \\
CTR-GCN & 0.616 & 0.585 & $-$0.032\,{\scriptsize [$-$0.072, $+$0.006]} \\
MotionBERT & 0.630 & 0.619 & $-$0.011\,{\scriptsize [$-$0.040, $+$0.014]} \\
RF & 0.534 & 0.551 & $+$0.016\,{\scriptsize [$+$0.002, $+$0.034]} \\
\midrule
\multicolumn{4}{l}{\emph{TRSP, stroke survivors held out}} \\
ST-GCN & 0.342 & 0.276 & $-$0.066\,{\scriptsize [$-$0.093, $-$0.012]} \\
CTR-GCN & 0.307 & 0.253 & $-$0.055\,{\scriptsize [$-$0.089, $+$0.002]} \\
MotionBERT & 0.301 & 0.281 & $-$0.019\,{\scriptsize [$-$0.048, $+$0.003]} \\
RF & 0.249 & 0.249 & $+$0.001\,{\scriptsize [$-$0.050, $+$0.002]} \\
\bottomrule
\end{tabular}
\end{table*}
\begin{table*}[!t]
\centering
\caption{Per-error recall with and without card synthesis (exploratory analysis of the stored test predictions). Top: MotionBERT, every exercise and label, sorted by the recall without cards; $\Delta$ with its paired 95\% subject-level bootstrap interval. Bottom: all classifiers; number of error codes with an interval above / below 0, mean change for errors with an original recall below and above 0.6, correlation between original recall and change, and the change of correct-class recall (arm abduction, shoulder extension, squat).}
\label{supp:tab:pererror}
\scriptsize
\setlength{\tabcolsep}{6pt}
\begin{tabular}{llccc}
\toprule
Exercise & Label & Original & + Cards & $\Delta$ [95\% CI] \\
\midrule
\multicolumn{5}{l}{\emph{MotionBERT, leave one subject out}} \\
squat & knees inside & 0.319 & 0.421 & $+$0.102\,{\scriptsize[$+$0.033, $+$0.175]} \\
squat & knees forward & 0.396 & 0.416 & $+$0.019\,{\scriptsize[$-$0.013, $+$0.068]} \\
arm abduction & bent arm & 0.411 & 0.531 & $+$0.120\,{\scriptsize[$+$0.041, $+$0.185]} \\
squat & torso to side & 0.413 & 0.415 & $+$0.001\,{\scriptsize[$-$0.035, $+$0.036]} \\
arm abduction & elevated shoulder & 0.450 & 0.436 & $-$0.013\,{\scriptsize[$-$0.059, $+$0.041]} \\
shoulder extension & arm to side & 0.554 & 0.552 & $-$0.001\,{\scriptsize[$-$0.048, $+$0.037]} \\
arm abduction & head to side & 0.576 & 0.658 & $+$0.082\,{\scriptsize[$+$0.015, $+$0.194]} \\
shoulder extension & bent arm & 0.583 & 0.620 & $+$0.037\,{\scriptsize[$-$0.021, $+$0.092]} \\
shoulder extension & elevated shoulder & 0.648 & 0.593 & $-$0.056\,{\scriptsize[$-$0.085, $-$0.017]} \\
arm abduction & arm forward & 0.660 & 0.735 & $+$0.075\,{\scriptsize[$+$0.051, $+$0.097]} \\
arm abduction & low abduction & 0.682 & 0.691 & $+$0.008\,{\scriptsize[$-$0.067, $+$0.101]} \\
squat & shallow squat & 0.740 & 0.806 & $+$0.065\,{\scriptsize[$+$0.018, $+$0.113]} \\
squat & lifted heels & 0.844 & 0.848 & $+$0.004\,{\scriptsize[$-$0.053, $+$0.069]} \\
shoulder extension & torso forward & 0.853 & 0.870 & $+$0.017\,{\scriptsize[$-$0.010, $+$0.050]} \\
shoulder extension & torso rotation & 0.924 & 0.905 & $-$0.018\,{\scriptsize[$-$0.041, $-$0.001]} \\
arm abduction & correct & 0.571 & 0.547 & $-$0.024\,{\scriptsize[$-$0.107, $+$0.128]} \\
squat & correct & 0.671 & 0.609 & $-$0.061\,{\scriptsize[$-$0.120, $+$0.006]} \\
shoulder extension & correct & 0.722 & 0.654 & $-$0.068\,{\scriptsize[$-$0.108, $-$0.037]} \\
\midrule
\multicolumn{5}{l}{\emph{MotionBERT, cross-view}} \\
arm abduction & bent arm & 0.217 & 0.460 & $+$0.243\,{\scriptsize[$+$0.120, $+$0.410]} \\
squat & torso to side & 0.313 & 0.300 & $-$0.013\,{\scriptsize[$-$0.077, $+$0.053]} \\
arm abduction & elevated shoulder & 0.327 & 0.320 & $-$0.007\,{\scriptsize[$-$0.047, $+$0.050]} \\
squat & knees forward & 0.377 & 0.470 & $+$0.093\,{\scriptsize[$+$0.040, $+$0.150]} \\
shoulder extension & bent arm & 0.387 & 0.343 & $-$0.043\,{\scriptsize[$-$0.093, $-$0.003]} \\
shoulder extension & elevated shoulder & 0.463 & 0.447 & $-$0.017\,{\scriptsize[$-$0.060, $+$0.027]} \\
arm abduction & arm forward & 0.467 & 0.587 & $+$0.121\,{\scriptsize[$-$0.012, $+$0.243]} \\
squat & knees inside & 0.470 & 0.530 & $+$0.060\,{\scriptsize[$-$0.037, $+$0.153]} \\
shoulder extension & arm to side & 0.502 & 0.540 & $+$0.038\,{\scriptsize[$-$0.006, $+$0.080]} \\
arm abduction & head to side & 0.594 & 0.641 & $+$0.048\,{\scriptsize[$-$0.006, $+$0.120]} \\
arm abduction & low abduction & 0.730 & 0.733 & $+$0.003\,{\scriptsize[$-$0.073, $+$0.057]} \\
squat & shallow squat & 0.790 & 0.781 & $-$0.010\,{\scriptsize[$-$0.080, $+$0.057]} \\
squat & lifted heels & 0.897 & 0.873 & $-$0.023\,{\scriptsize[$-$0.070, $+$0.030]} \\
shoulder extension & torso forward & 0.910 & 0.917 & $+$0.007\,{\scriptsize[$-$0.013, $+$0.037]} \\
shoulder extension & torso rotation & 0.970 & 0.967 & $-$0.003\,{\scriptsize[$-$0.027, $+$0.013]} \\
arm abduction & correct & 0.450 & 0.389 & $-$0.061\,{\scriptsize[$-$0.190, $+$0.125]} \\
shoulder extension & correct & 0.553 & 0.501 & $-$0.052\,{\scriptsize[$-$0.068, $-$0.033]} \\
squat & correct & 0.669 & 0.596 & $-$0.073\,{\scriptsize[$-$0.167, $+$0.017]} \\
\bottomrule
\end{tabular}
\par\vspace{8pt}
\begin{tabular}{llccccl}
\toprule
Protocol & Classifier & up / down & $\Delta$, recall $<0.6$ & $\Delta$, recall $\ge0.6$ & $r$ & $\Delta$ correct \\
\midrule
LOSO & ST-GCN & 2 / 4 & $+$0.022 & $-$0.017 & $-$0.36 & $+$0.159, $+$0.105, $+$0.073 \\
LOSO & CTR-GCN & 3 / 1 & $+$0.049 & $+$0.012 & $-$0.48 & $+$0.024, $-$0.021, $+$0.020 \\
LOSO & MotionBERT & 5 / 2 & $+$0.043 & $+$0.014 & $-$0.37 & $-$0.024, $-$0.068, $-$0.061 \\
LOSO & RF & 3 / 0 & $+$0.016 & $+$0.021 & $-$0.01 & $-$0.032, $-$0.066, $-$0.004 \\
cross-view & ST-GCN & 3 / 2 & $+$0.034 & $+$0.002 & $-$0.47 & $+$0.015, $+$0.055, $-$0.033 \\
cross-view & CTR-GCN & 3 / 1 & $+$0.071 & $-$0.003 & $-$0.51 & $-$0.116, $-$0.039, $-$0.011 \\
cross-view & MotionBERT & 2 / 1 & $+$0.052 & $-$0.005 & $-$0.45 & $-$0.061, $-$0.052, $-$0.073 \\
cross-view & RF & 2 / 0 & $+$0.044 & $+$0.016 & $-$0.36 & $-$0.095, $-$0.099, $-$0.035 \\
\bottomrule
\end{tabular}
\end{table*}
\begin{table*}[!t]
\centering
\caption{Card-text head (CTR-GCN, REHAB26, leave one subject out). Left: errors withheld from the real training data (one error code per exercise in each of five rotations, 3 seeds): recall of the withheld error with the card text alone (no synthesis), with card synthesis, the paired change with its 95\% subject-level bootstrap interval, and the recall when real examples of the error are in training. Right: every card's text bank replaced by its plain class name (real training data plus card synthesis), balanced accuracy and paired difference.}
\label{supp:tab:cardhead}
\scriptsize
\setlength{\tabcolsep}{3.5pt}
\begin{tabular}{llcccc}
\toprule
Exercise & Withheld error & Text only & + Synthesis & $\Delta$ [95\% CI] & Real examples \\
\midrule
arm abduction & low abduction & 0.000 & 0.261 & $+$0.261\,{\scriptsize[$+$0.131, $+$0.430]} & 0.620 \\
arm abduction & bent arm & 0.000 & 0.181 & $+$0.181\,{\scriptsize[$+$0.038, $+$0.377]} & 0.194 \\
arm abduction & arm forward & 0.000 & 0.145 & $+$0.145\,{\scriptsize[$+$0.079, $+$0.197]} & 0.647 \\
arm abduction & head to side & 0.000 & 0.054 & $+$0.054\,{\scriptsize[$+$0.018, $+$0.097]} & 0.413 \\
arm abduction & elevated shoulder & 0.000 & 0.000 & $+$0.000\,{\scriptsize[$+$0.000, $+$0.000]} & 0.440 \\
shoulder extension & torso rotation & 0.000 & 0.184 & $+$0.184\,{\scriptsize[$+$0.091, $+$0.277]} & 0.869 \\
shoulder extension & arm to side & 0.000 & 0.062 & $+$0.062\,{\scriptsize[$+$0.008, $+$0.115]} & 0.383 \\
shoulder extension & torso forward & 0.000 & 0.061 & $+$0.061\,{\scriptsize[$+$0.026, $+$0.093]} & 0.810 \\
shoulder extension & bent arm & 0.000 & 0.014 & $+$0.014\,{\scriptsize[$+$0.002, $+$0.027]} & 0.435 \\
shoulder extension & elevated shoulder & 0.000 & 0.000 & $+$0.000\,{\scriptsize[$+$0.000, $+$0.000]} & 0.655 \\
squat & knees inside & 0.000 & 0.056 & $+$0.056\,{\scriptsize[$+$0.020, $+$0.091]} & 0.236 \\
squat & shallow squat & 0.004 & 0.050 & $+$0.046\,{\scriptsize[$-$0.004, $+$0.139]} & 0.633 \\
squat & knees forward & 0.000 & 0.000 & $+$0.000\,{\scriptsize[$+$0.000, $+$0.000]} & 0.269 \\
squat & lifted heels & 0.000 & 0.000 & $+$0.000\,{\scriptsize[$+$0.000, $+$0.000]} & 0.875 \\
squat & torso to side & 0.000 & 0.000 & $+$0.000\,{\scriptsize[$+$0.000, $+$0.000]} & 0.378 \\
\midrule
mean & & 0.000 & 0.071 & $+$0.071 & 0.524 \\
\bottomrule
\end{tabular}\hspace{1.2em}\begin{tabular}[t]{lc}
\toprule
Text bank & Bal. acc. \\
\midrule
card texts (five seeds) & 0.609 \\
class names (3 seeds) & 0.614 \\
\midrule
$\Delta$ names $-$ texts & $+$0.005 \\
\quad 95\% CI & [$+$0.001, $+$0.010] \\
$\Delta$, 3 common seeds & $+$0.009 \\
\quad 95\% CI & [$-$0.000, $+$0.018] \\
\bottomrule
\end{tabular}
\end{table*}

\textbf{Classifiers.} ST-GCN and CTR-GCN use the official model definitions and classification heads, with joints
resampled to 100 frames (missing joints set to 0), Adam with learning rate $10^{-3}$ and weight decay $10^{-4}$, 60
epochs, cosine schedule, batch 32, class-balanced cross-entropy, and augmentation by rotation about the vertical axis
($\pm$15$^\circ$), scaling (0.9 to 1.1) and temporal resampling jitter. MotionBERT fine-tunes the released pretrained
DSTformer with its action head: the 17 Human3.6M joints resampled to 81 frames enter as two views (frontal and sagittal
projections) whose features the head averages; AdamW with learning rates $10^{-4}$ (backbone) and $10^{-3}$ (head),
weight decay 0.01, 30 epochs, cosine schedule, batch 32, dropout 0.5, bfloat16, the same augmentation. The random forest
(500 trees, balanced class weights) uses 32 joint-angle and position signals (elbow, knee and hip flexion, arm elevation
and plane, trunk lean and rotation, shoulder tilt, head angles, pelvis, knee and heel positions), each summarised by
seven statistics (mean, SD, minimum, maximum, 10th and 90th percentiles, mean absolute frame difference) and ten
resampled values; on TRSP a frame is described by the signals at the frame and their mean, SD and 5-frame difference
over its 31-frame window. The Rehab-Pile models run the repository's code unchanged with its published
hyper-parameters (min-max normalisation per coordinate on the training set, 1,500 epochs, batch 64, five runs, model
kept by training loss) on inputs of 100 frames. All classifiers are trained per exercise and predict the arg max over
the exercise's labels; the last epoch is evaluated, and no setting is chosen on a test subject.

\textbf{Card synthesis in training.} In every epoch, $\rho\,|C_F|$ fresh synthetic errors join the training data
(one draw for the random forest); class weights come from the real labels plus the first epoch's synthetic labels. The
Rehab-Pile models receive one draw at $\rho=1$, added to their training set. Table~\ref{supp:tab:ratio} shows how $\rho$ was
chosen for the other classifiers. The card-text head uses the same backbones and recipes with $\rho=1$, chosen on the
same development split; it calls a repetition erroneous when the predicted error probability is at least 0.5, and then
names the card with the highest mean text similarity among the cards of the exercise.

\textbf{Software and hardware.} Every run used one NVIDIA GH200 GPU, PyTorch 2.7.1 (CUDA 12.8), NumPy 2.2.6, SciPy
1.17.1 and scikit-learn 1.9.1; the Rehab-Pile models ran in an NVIDIA TensorFlow container. Every configuration was
trained with seeds 0 to 4 (five runs for the Rehab-Pile models).

\section{Additional tables}
\label{supp:sec:tables}
Tables~\ref{supp:tab:balacc} to~\ref{supp:tab:cardhead} give the numbers that the paper cites from the supplement: the
intervals of Table~1 (Table~\ref{supp:tab:balacc}), macro F1 (Table~\ref{supp:tab:macro}), the controls of Table~2
(Table~\ref{supp:tab:controls}), patients and stroke survivors (Table~\ref{supp:tab:transfer}), per-error recall
(Table~\ref{supp:tab:pererror}) and the card-text head (Table~\ref{supp:tab:cardhead}).

\end{document}